\documentclass{article}
\usepackage{iclr2027_conference,times}

\usepackage{hyperref}
\usepackage{url}
\usepackage{latexml} 

\hypersetup{pdftitle={Looping in Context: Node Classification with Looped Prior-Fitted Networks},
            pdfauthor={Jeongwhan Choi, Jonghyeok Shin, Jongwoo Kim, Woosung Kang, Noseong Park}}

\usepackage{amsmath,amssymb,amsthm}
\usepackage{booktabs}
\usepackage{multirow}
\usepackage{graphicx}
\usepackage[skip=2pt,font=small]{subcaption}
\newcommand{\subfigc}[3]{\begin{subfigure}[t]{#2}\centering\IfFileExists{figs/#1.pdf}{\includegraphics[width=\linewidth]{figs/#1.pdf}}{\figplaceholder{4}{3}}\caption{#3}\end{subfigure}}

\usepackage{xcolor}
\usepackage{tcolorbox}\tcbuselibrary{skins,breakable}
\usepackage{tikz}\usetikzlibrary{arrows.meta}
\definecolor{dioBlueF}{HTML}{DAE8FC}\definecolor{dioBlueS}{HTML}{6C8EBF}
\definecolor{dioGreenF}{HTML}{D5E8D4}\definecolor{dioGreenS}{HTML}{82B366}
\definecolor{dioOrangeF}{HTML}{FFE6CC}\definecolor{dioOrangeS}{HTML}{D79B00}
\definecolor{dioYellowF}{HTML}{FFF2CC}\definecolor{dioYellowS}{HTML}{D6B656}
\definecolor{dioRedF}{HTML}{F8CECC}\definecolor{dioRedS}{HTML}{B85450}
\definecolor{dioPurpleF}{HTML}{E1D5E7}\definecolor{dioPurpleS}{HTML}{9673A6}
\definecolor{dioGrayF}{HTML}{F5F5F5}\definecolor{dioGrayS}{HTML}{666666}
\tikzset{
  dio/.style={draw=dioGrayS,fill=dioGrayF,rounded corners=2pt,line width=0.5pt,inner sep=2pt,minimum height=0.32cm,font=\scriptsize,align=center},
  dioblue/.style={dio,draw=dioBlueS,fill=dioBlueF},
  diogreen/.style={dio,draw=dioGreenS,fill=dioGreenF},
  dioorange/.style={dio,draw=dioOrangeS,fill=dioOrangeF},
  dioyellow/.style={dio,draw=dioYellowS,fill=dioYellowF},
  diored/.style={dio,draw=dioRedS,fill=dioRedF},
  diopurple/.style={dio,draw=dioPurpleS,fill=dioPurpleF},
  dioarr/.style={-{Latex[length=1.3mm,width=1.1mm]},line width=0.5pt,draw=dioGrayS},
  diotag/.style={draw=dioGrayS,fill=white,rounded corners=1.5pt,line width=0.4pt,inner sep=2pt,minimum width=0.85cm,minimum height=0.3cm,font=\scriptsize,align=center},
  diolayer/.style={draw=dioGrayS,fill=dioGrayF,line width=0.5pt,minimum width=0.62cm,minimum height=0.2cm,inner sep=0},
}

\usepackage{enumitem}
\usepackage{pifont}
\usepackage{titletoc}
\titlecontents{lsection}[1.8em]{\addvspace{3pt}}{\contentslabel{1.8em}}{\hspace*{-1.8em}}{\titlerule*[0.6pc]{.}\contentspage}

\newtheorem{proposition}{Proposition}
\newcommand{\antag}[2]{\ding{#1}\,\textsc{#2}}
\newcommand{\anSim}{\antag{172}{Sim}}\newcommand{\anProbe}{\antag{173}{Probe}}\newcommand{\anGeom}{\antag{174}{Geom}}
\newcommand{\anLens}{\antag{175}{Lens}}\newcommand{\anAblate}{\antag{176}{Ablate}}\newcommand{\anRepair}{\antag{177}{Repair}}
\newcommand{\todo}[1]{{\color{blue}\textit{[TODO: #1]}}}
\newtcolorbox{takeaway}[1]{enhanced,breakable,colback=black!2.5!white,colframe=black!18!white,boxrule=0.4pt,arc=2pt,
  left=7pt,right=7pt,top=4.5pt,bottom=4.5pt,boxsep=0pt,before skip=6pt,after skip=6pt,
  before upper={\textbf{#1.}\ }}
\newcommand{\figplaceholder}[2]{%
  \begin{tikzpicture}
    \draw[fill=gray!8,draw=gray!60,dashed] (0,0) rectangle (#1,#2);
    \node[align=center,text=gray!70] at (#1/2,#2/2) {\small figure placeholder};
  \end{tikzpicture}}
\usepackage[varqu]{zi4}
\newcommand{\M}[1]{\texttt{#1}}
\newcommand{\NP}{\M{NodePFN}}
\newcommand{\NPL}{\M{NodePFN-12L}}
\newcommand{\NPone}{\M{NodePFN-1L}}
\newcommand{\LNP}{\M{Looped NodePFN}}
\newcommand{\LoopA}{\M{Loop-1L}}
\newcommand{\LoopB}{\M{Loop-2L}}
\newcommand{\GP}{\M{GraphPFN}}

\title{Looping in Context: Node Classification with Looped Prior-Fitted Networks}

\iflatexml
\author{Jeongwhan~Choi\textsuperscript{1}\thanks{Part of this work was done while visiting Georgia Institute of Technology.}, Jonghyeok~Shin\textsuperscript{2}, Jongwoo~Kim\textsuperscript{3}, Woosung~Kang\textsuperscript{2}, Noseong~Park\textsuperscript{2}\thanks{Corresponding author.}\\
\textsuperscript{1}Information \& Electronics Research Institute, KAIST\\
\textsuperscript{2}School of Computing, KAIST\\
\textsuperscript{3}Department of Industrial \& Systems Engineering, KAIST}
\else
\author{Jeongwhan~Choi\textsuperscript{1}\thanks{Part of this work was done while visiting Georgia Institute of Technology.}\phantom{$^{*}$}, Jonghyeok~Shin\textsuperscript{2}, Jongwoo~Kim\textsuperscript{3}, Woosung~Kang\textsuperscript{2}, Noseong~Park\textsuperscript{2}\thanks{Corresponding author.}\\
{\normalfont\small \textsuperscript{1}Information \& Electronics Research Institute, KAIST \quad \textsuperscript{2}School of Computing, KAIST} \\
{\normalfont\small \textsuperscript{3}Department of Industrial \& Systems Engineering, KAIST} \\
{\normalfont\small \texttt{\{jeongwhan.choi, noseong\}@kaist.ac.kr}}
}
\fi

\iclrfinalcopy
\begin{document}

\maketitle

\vspace{-1.6\baselineskip}

\begin{abstract}
Prior-fitted networks (PFNs) for graphs classify nodes on arbitrary graphs in a single forward pass. However, how their predictions are formed across layers remains unclear. For tabular foundation models, mechanistic studies show that depth performs iterative \emph{refinement} and that a single looped transformer block can recover a full-depth model. We investigate whether this holds for graphs, where each layer also performs one hop of \emph{propagation}. Six mechanistic experiments on the 12-layer \NP{} across 23 benchmarks show that depth plays two roles. The attention branch transfers the labels in the first layer and becomes redundant and self-repairing in later layers. The message-passing branch remains necessary on homophilous graphs, where the loss caused by removing one hop persists to the last layer. The depth at which predictions form increases with homophily in both \NP{} and \GP{}, and a two-class analysis explains why no fixed depth is optimal across homophily levels. We propose \textbf{\LNP{}}, which applies a single block repeatedly and selects its depth for each graph \emph{in context} from held-out labeled nodes, without gradient updates or additional parameters. With one-tenth of the parameters, it achieves a mean score of $64.0\%$, compared with $64.6\%$ for the 12-layer model, although it is less accurate on heterophilous graphs, and predicts up to 5.1 times faster once its depth is selected. Thus, a single block suffices for \NP{}, provided that its iterations and message-passing steps are chosen per graph.
\end{abstract}

\section{Introduction}
Prior-fitted networks (PFNs) for graphs classify the nodes of an arbitrary graph in a single forward pass, taking the labeled nodes as context and predicting the unlabeled ones with no dataset-specific training~\citep{choi2026nodepfn,eremeev2026graphpfn}, in the manner of prior-fitted networks for tabular data~\citep{muller2022pfn,hollmann2023tabpfn,hollmann2025tabpfn}. Two such models have been proposed in the past year. \NP{}~\citep{choi2026nodepfn} stacks 12 layers, each combining attention over the context with message passing over the graph (29M parameters, \NPL{} below), and \GP{}~\citep{eremeev2026graphpfn} wraps a frozen tabular foundation model with a graph adapter after every layer. These models apply the same depth to every graph, whether or not neighboring nodes share labels. This depth determines the number of parameters and the computational cost per query. However, it remains unclear how such models use their depth, which raises two practical questions. How small can a PFN for graphs be, and can its computation be adapted to the input graph?

\begin{figure}[t]
\centering
\subfigc{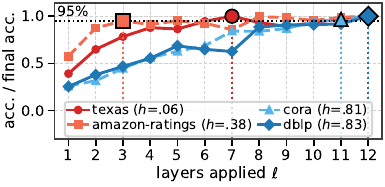}{0.47\textwidth}{Prediction depth varies by graph}\hfill\subfigc{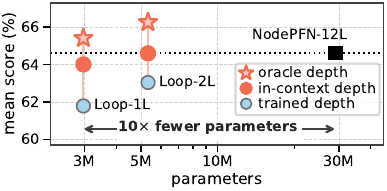}{0.47\textwidth}{Accuracy vs.\ parameters}
\caption{\textbf{Each graph needs its own depth, and one looped block can provide it.} (a) \NP{} without feature pre-smoothing ($k{=}0$, \S\ref{sec:preproc}), large markers at the first layer within 95\% of final accuracy. Graphs with high $h$ are homophilous, those with low $h$ heterophilous. (b) ICDS improves \LoopA{} from $61.8\%$ to $64.0\%$, against $64.6\%$ for \NPL{} with ten times the parameters.}
\label{fig:teaser}
\vspace{-14pt}
\end{figure}

The first question was recently studied for tabular foundation models. \citet{balef2026onelayer} showed that depth in a TabPFN-style model performs iterative refinement, that middle layers are largely redundant, and that one transformer block looped six times recovers a six-layer model. Their study does not address \emph{when} more depth is needed or how a frozen model could choose it at test time.

\paragraph{Hypothesis: one block may suffice if its depth depends on the graph.} For graphs the first question cannot be separated from the second, because each layer of a PFN for graphs performs two operations. An attention branch refines the query representations against the labeled context, and a message-passing branch expands every node's receptive field by one hop. As a result, depth determines both the amount of refinement (\emph{how long to think}) and the size of the receptive field (\emph{how far to look}), and a stack of layers couples the two. The appropriate receptive field, however, depends on the graph. Let $h$ be the edge homophily, the fraction of edges joining same-label nodes~\citep{zhu2020beyond}. Propagation is generally beneficial when $h$ is high and can smooth out the class signal when $h$ is low~\citep{luan2023homophily,rusch2023survey,ma2022homophily}. A GNN trained on the target graph can tune its depth to $h$. A PFN for graphs is never trained on the target graph, so its depth is either fixed for every graph or chosen at inference. Therefore, if one block is sufficient, its number of iterations is expected to increase with $h$. Figure~\ref{fig:teaser}a supports this for \NP{}, whose predictions are complete by layer 6.9 on heterophilous and 10.0 on homophilous graphs on average (\S\ref{sec:lens}).

\paragraph{Findings: one block suffices, and the depth depends on the graph.} We test this hypothesis with six mechanistic experiments on \NP{} that separate the two branches and repeat them on \GP{} (\S\ref{sec:mech}). The two roles are not symmetric. The attention branch transfers the labels in the first layer and only refines in later layers. When a later attention block is removed, the layers that follow repair the loss, so one block can replace them. The message-passing branch adds one hop per layer, and later layers only partly repair the loss caused by removing a hop. The depth required by a graph increases with its homophily in both \NP{} and \GP{}.

\paragraph{Method: loop one block, and pick the depth per graph.} A two-class analysis further shows that no single depth is optimal for all graphs. To this end, we propose \emph{looping in context} and build \LNP{}\footnote{Code is available at \url{https://github.com/jeongwhanchoi/looped-nodepfn}.} on it (\S\ref{sec:method}). One \NP{} block, with both its attention and message-passing branches, replaces the interchangeable layers, and the labeled context determines how many times the block is applied. We train the block to be looped and, at inference, score each iteration \emph{in context} on a held-out subset of the labeled nodes and select the best iteration, with no gradient step and no extra parameter (in-context depth selection, ICDS). In Figure~\ref{fig:teaser}b the looped block reaches $64.0\%$ against $64.6\%$ for \NPL{} with a tenth of the parameters, and its depth follows the graph. An oracle depth would increase its accuracy to $65.4\%$, which leaves room for better depth selection. Overall, a PFN for graphs can consist of a single block whose computation is adapted to each graph.

Our contributions are:
\begin{enumerate}[leftmargin=*,itemsep=0pt,topsep=2pt]
\item \textbf{A branch-level mechanistic study of \NP{}, with a comparison to \GP{}} (\S\ref{sec:mech}). Labels are transferred once, by the first layer's attention, and later attention is self-repairing. Message passing matters most on homophilous graphs, and prediction depth grows with homophily.
\item \textbf{\LNP{} with in-context depth selection} (\S\ref{sec:method}). A contextual stochastic block model (cSBM) analysis shows that no fixed depth is optimal across homophily levels (Proposition~\ref{prop:snr}), so one \NP{} block is looped and ICDS picks its iterations per graph from the labeled context.
\item \textbf{$10\times$ fewer parameters, faster prediction, comparable performance on average} (\S\ref{sec:exp}). \LNP{} with a one-layer block (2.97M parameters vs.\ 29.0M) nears \NPL{}'s mean score (Fig.~\ref{fig:teaser}b, Table~\ref{tab:main}) and, because ICDS selects fewer iterations than the training depth on 19 of the 23 graphs, predicts up to 5.1 times faster (2.2 times on the median graph, Appendix~\ref{app:loop}).
\end{enumerate}

\section{Background}
\begin{figure}[t]
\centering
\begin{subfigure}[b]{0.32\textwidth}\centering\begin{tikzpicture}[x=1cm,y=1cm,font=\scriptsize]
\node[dioblue,minimum width=1.0cm] (in) at (1.0,2.55) {$H^{(\ell-1)}$};
\node[dioorange,minimum width=0.8cm] (att) at (0.38,1.85) {attn.};
\node[diogreen,minimum width=0.8cm] (mp) at (1.62,1.85) {msg.\ pass.};
\node[dioblue,minimum width=1.7cm] (sum) at (1.0,1.15) {sum of streams};
\node[dioblue,minimum width=1.0cm] (out) at (1.0,0.45) {$H^{(\ell)}$};
\draw[dioarr] (in) -- (att); \draw[dioarr] (in) -- (mp); \draw[dioarr] (att) -- (sum); \draw[dioarr] (mp) -- (sum); \draw[dioarr] (sum) -- (out);
\draw[dioGrayS,line width=0.5pt] (2.45,2.75) -- (2.6,2.75) -- (2.6,0.2) -- (2.45,0.2);
\node[diotag,anchor=west] at (2.68,2.42) {\anSim};
\node[diotag,anchor=west] at (2.68,1.78) {\anProbe};
\node[diotag,anchor=west] at (2.68,1.14) {\anGeom};
\node[diotag,anchor=west] at (2.68,0.5) {\anLens};
\end{tikzpicture}\caption{Readouts on a \NP{} layer}\end{subfigure}\hfill\begin{subfigure}[b]{0.36\textwidth}\centering\begin{tikzpicture}[x=1cm,y=1cm,font=\scriptsize]
\foreach \x/\lab in {0.45/{skip\\layer $m$},1.6/{repeat\\layer $m$},2.75/{swap\\$m$, $m{+}1$},3.9/{zero one\\branch}}{
  \node[font=\scriptsize,anchor=south,align=center] at (\x,2.35) {\lab};
  \foreach \i in {0,1,2,3}{\node[diolayer] at (\x,0.75+0.36*\i) {};}
}
\draw[dioRedS,line width=1pt] (0.15,1.38) -- (0.75,1.58); \draw[dioRedS,line width=1pt] (0.15,1.58) -- (0.75,1.38);
\draw[dioarr,draw=dioRedS,line width=0.6pt] (1.93,1.37) arc[start angle=-90,end angle=90,radius=0.1];
\draw[{Latex[length=1.3mm,width=1.1mm]}-{Latex[length=1.3mm,width=1.1mm]},draw=dioRedS,line width=0.6pt] (3.08,1.42) to[bend right=60] (3.08,1.82);
\fill[dioRedF,draw=dioRedS,line width=0.5pt] (3.6,1.385) rectangle (3.9,1.555);
\node[diotag] at (1.55,0.3) {\anAblate};\node[diotag] at (2.85,0.3) {\anRepair};
\end{tikzpicture}\caption{Interventions on the execution order}\end{subfigure}\hfill\begin{subfigure}[b]{0.26\textwidth}\centering\begin{tikzpicture}[x=1cm,y=1cm,font=\scriptsize]
\node[diopurple,minimum width=1.9cm] (g0) at (1.0,2.55) {LimiX layer (frozen)};
\node[diogreen,minimum width=1.9cm] (g1) at (1.0,1.85) {graph attention};
\node[diopurple,minimum width=1.9cm] (g2) at (1.0,1.15) {MLP};
\draw[dioarr] (g0) -- (g1); \draw[dioarr] (g1) -- (g2);
\draw[dioarr] (g0.east) -- ++(0.25,0) |- (g2.east);
\node[dioblue,minimum width=1.0cm] (t) at (1.0,0.45) {target token};
\draw[dioarr] (g2) -- (t);
\end{tikzpicture}\caption{\GP{} layer}\end{subfigure}
\caption{\textbf{What we measure, and where.} (a) A \NP{} layer runs attention (over context and query rows) and graph message passing in parallel and sums them, and the residual stream after every layer is read by \anSim, \anProbe, \anGeom\ and \anLens\ (\S\ref{sec:rep}--\ref{sec:lens}). (b) Interventions on the execution order (skip, repeat or swap a layer, or zero one branch in red), scored by \anAblate\ and \anRepair\ (\S\ref{sec:ablation}). (c) A \GP{} layer (a frozen LimiX layer, a graph-attention adapter and an MLP), whose target token is read in the same way (Appendix~\ref{app:graphpfn}).}
\label{fig:overview}
\end{figure}
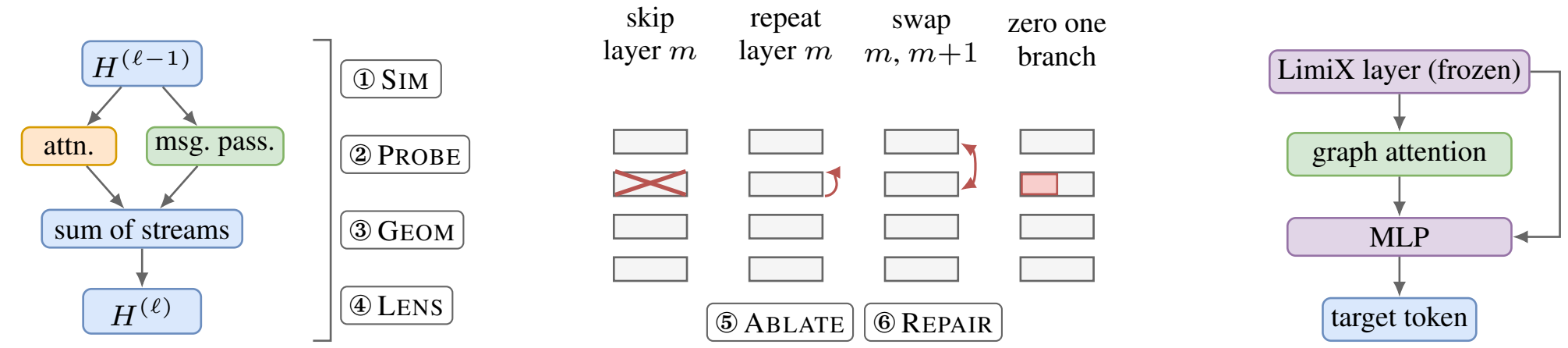

\paragraph{\NP{}.}
\NP{}~\citep{choi2026nodepfn} is pretrained on synthetic graphs whose homophily spans $h\in[0.1,0.9]$. Nodes form a sequence $[\,\text{context};\text{query}\,]$, in which context rows carry their label in the input embedding and query rows do not. Each of its $L=12$ GPS-style layers~\citep{rampasek2022gps} maintains a residual stream $H^{(\ell)}\in\mathbb{R}^{N\times d}$ and computes
\begin{equation}
\begin{aligned}
H_{\text{mp}}  &= \mathrm{LN}_{\text{mp}}\!\big(H^{(\ell)}+\mathrm{GCN}(H^{(\ell)},A)\big), &\quad
H_{\text{att}} &= \mathrm{LN}_{\text{att}}\!\big(H^{(\ell)}+\mathrm{Attn}(H^{(\ell)})\big),\\
H^{(\ell+1)}   &= \mathrm{LN}_{2}\!\big(\tilde H+\mathrm{FFN}(\tilde H)\big), &\quad
\tilde H &= H_{\text{mp}}+H_{\text{att}},
\end{aligned}
\label{eq:layer}
\end{equation}
where $\mathrm{GCN}$ is a one-hop graph convolution over the normalized adjacency (with self-loops) and $\mathrm{Attn}$ applies self-attention among context rows and cross-attention from query rows to context rows, as in PFNs. The two branches are computed in parallel from the same input and \emph{summed} as two separately normalized residual streams, which allows us to intervene on one branch while leaving the other intact (Fig.~\ref{fig:overview}a). \NPL{} has $d=512$, 4 heads, and 29.0M parameters.

\paragraph{\GP{}.}
\GP{}~\citep{eremeev2026graphpfn} wraps every layer of the frozen tabular foundation model LimiX~\citep{zhang2025limix} with a zero-initialized graph-attention adapter and an MLP (Fig.~\ref{fig:overview}c). Only the adapters were trained, and its own evaluation pipeline applies no feature smoothing. We use it as a second, architecturally different PFN for graphs on which to repeat the depth readouts, with details in Appendix~\ref{app:graphpfn}. Other graph foundation models~\citep{liu2024ofa,tang2024graphgpt,zhao2025graphany} and PFNs for tabular data~\citep{hollmann2023tabpfn,hollmann2025tabpfn,qu2025tabicl} and sequential recommendation~\citep{kang2026srpfn} are related but outside the scope of this study.
\paragraph{Analysis protocol.}
We reuse the mechanistic protocol that \citet{balef2026onelayer} developed for tabular foundation models wherever possible, so that differences we report are attributable to the graph setting rather than to methodology. Its readouts on the residual stream are embedding similarity, probing, separation gap and a logit lens with per-layer tuned decoders (Fig.~\ref{fig:overview}a), and its interventions are layer skip, repeat and swap with a self-repair readout (Fig.~\ref{fig:overview}b). Because the two branches of a \NP{} layer are summed, we can also zero one branch of one layer while leaving the other intact (red in Fig.~\ref{fig:overview}b). Section~\ref{sec:related} contrasts their findings with ours.

\paragraph{Depth and homophily.}
Repeated propagation drives node representations toward a degree-weighted constant, which the Dirichlet energy $E(H)=\mathrm{tr}(H^\top\tilde{L}H)/\|H\|_F^2$ measures~\citep{oono2020expressive,cai2020note,rusch2023survey}, and whether propagation improves or degrades linear separability depends on homophily and degree~\citep{baranwal2021graph,ma2022homophily,luan2023homophily}. Both quantities recur in \S\ref{sec:mech} and \S\ref{sec:theory}.
\paragraph{Notation.}
$H^{(\ell)}$ is the residual stream after $\ell$ layers, $\rho$ is Spearman's rank correlation across graphs (over the 19 informative ones unless stated), accuracy is reported in \%, and methods are compared with a paired Wilcoxon signed-rank test over graph--split pairs.

\section{\texorpdfstring{What depth does in a PFN for graphs}{What depth does in a PFN for graphs}}
\label{sec:mech}
We use two kinds of experiments to examine the role of depth (Fig.~\ref{fig:overview}). Readouts examine the unchanged model after each layer to determine what the representation encodes (\S\ref{sec:rep}) and when the prediction is ready (\S\ref{sec:lens}). Interventions alter single layers to find which computations are needed (\S\ref{sec:ablation}). Every analysis separates homophilous from heterophilous graphs and is repeated on \GP{} (Appendix~\ref{app:graphpfn}). Appendix~\ref{app:gnntheory} relates the findings to GNN theory.
\paragraph{Setup.}
We analyze the released 12-layer \NP{} (\NPL) in a single forward pass of the official inference code (Appendix~\ref{app:mech}), without ensembling, so that each readout reflects a single computation. That pipeline smooths the input features $k$ times ($X\leftarrow\hat A X$) before the model, with a $k$ fixed per dataset. We call this pipeline with \NP{}'s own $k$ the \emph{standard} protocol, and the same pipeline with $k{=}0$ for every graph the \emph{no-smoothing} condition (\S\ref{sec:preproc}). The benchmarks are the 23 graphs of \citet{choi2026nodepfn}, 13 homophilous and 10 heterophilous. Four binary graphs at majority-class accuracy are drawn hollow and excluded from correlations. Early-exit readouts use per-layer decoders trained on \NP{}'s prior with a frozen backbone (\citealp{belrose2023tunedlens}; Appendix~\ref{app:mech}).

\subsection{Representation analysis}
\label{sec:rep}
\begin{figure}[t]
\centering
\subfigc{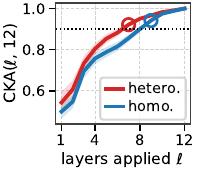}{0.243\textwidth}{CKA to the final layer}\hfill\subfigc{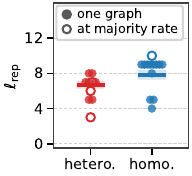}{0.243\textwidth}{$\ell_{\text{rep}}$ by group}\hfill\subfigc{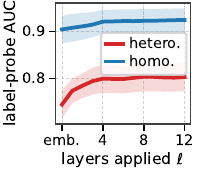}{0.243\textwidth}{label probe}\hfill\subfigc{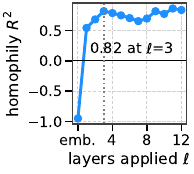}{0.243\textwidth}{homophily probe}
\caption{\anSim\ \textbf{Representations settle earlier on heterophilous graphs} (a, b). \anProbe\ \textbf{Class information is present at the input and homophily by layer~3} (c, d). Group mean $\pm$ s.e. Red: heterophilous, blue: homophilous, here and in every later figure. (a) Circles at $\ell_{\text{rep}}$, the first layer with CKA above $0.9$. (b) One dot per graph, and $\ell_{\text{rep}}$ rises with $h$. (d) Leave-one-graph-out $R^2$.}
\label{fig:repdepth}\label{fig:probe}
\end{figure}

\paragraph{\anSim\ Embedding similarity.} \citet{balef2026onelayer} found that most layers of a tabular foundation model barely change its representation. We first examine whether this also holds for graphs. Figure~\ref{fig:repdepth}a shows linear CKA~\citep{kornblith2019cka} between each layer's representation and the final one. A CKA near one means that two layers encode the same geometry, so a block of high CKA marks layers that refine the representation instead of restructuring it. In both groups the input embedding is isolated and layers~$\geq 4$ form one block, as in tabular models. On heterophilous graphs the block starts about two layers earlier ($\ell_{\text{rep}}$ of $6.3$ vs.\ $8.0$, Fig.~\ref{fig:repdepth}b), which suggests, depending on the CKA threshold (Appendix~\ref{app:mech}), that the graph affects how much depth the model uses.
\begin{takeaway}{Takeaway 1}
Most layers only refine the representation, as in tabular models, which makes one looped block plausible. On heterophilous graphs this stage starts two layers earlier.
\end{takeaway}

\paragraph{\anProbe\ Label and homophily probes.} Similarity does not reveal what the representation contains, so we probe it. A linear probe for the query labels asks when the information needed to classify the queries is present. Its AUC is already $0.74$ on heterophilous and $0.90$ on homophilous graphs at the input, and reaches $0.80$ and $0.92$ at layer~12 (Fig.~\ref{fig:repdepth}c). Therefore, most of this information comes from the query features. A second probe tests whether the model encodes the type of graph, to which its depth would have to adapt. A ridge probe for homophily on the pooled query embedding, evaluated leave-one-graph-out, explains none of the variance of $h$ at the input and $82\%$ of it after three layers, with no further gain (Fig.~\ref{fig:repdepth}d).
\begin{takeaway}{Takeaway 2}
The query features already contain much of the class information, and by layer~3 the model encodes the graph's homophily, long before its last layer.
\end{takeaway}

\clearpage
\begin{figure}[t]
\centering
\subfigc{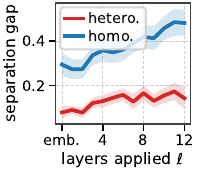}{0.243\textwidth}{\NP{}: separation}\hfill\subfigc{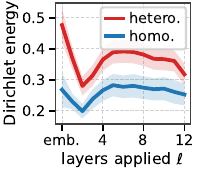}{0.243\textwidth}{\NP{}: energy}\hfill\subfigc{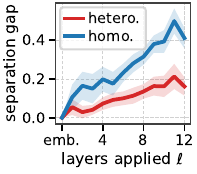}{0.243\textwidth}{\GP{}: separation}\hfill\subfigc{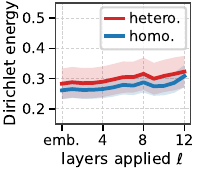}{0.243\textwidth}{\GP{}: energy}
\caption{\anGeom\ \textbf{Separation grows with depth, and smoothing happens early.} Separation gap $\Delta_\ell$ and Dirichlet energy $E$ per layer, group mean $\pm$ s.e. (\GP{}: target-token states).}
\label{fig:sepgap}
\end{figure}
\begin{figure}[t]
\centering
\subfigc{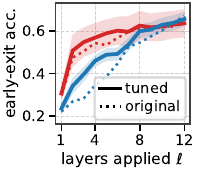}{0.243\textwidth}{\NP{}: accuracy}\hfill\subfigc{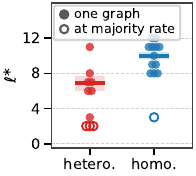}{0.243\textwidth}{\NP{}: $\ell^\ast$}\hfill\subfigc{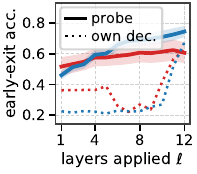}{0.243\textwidth}{\GP{}: accuracy}\hfill\subfigc{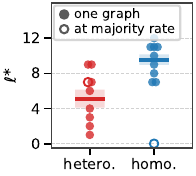}{0.243\textwidth}{\GP{}: $\ell^\ast$}
\caption{\anLens\ \textbf{Without pre-smoothing, the prediction is ready at a deeper layer on homophilous graphs.} \NP{} without pre-smoothing ($k{=}0$), \GP{} under its own protocol. Solid: tuned decoders (\NP{}) or a linear probe (\GP{}). Dotted: the model's own decoder. $\ell^\ast$: first layer within 95\% of final accuracy. Standard protocol in Fig.~\ref{fig:preproc}.}
\label{fig:lens}
\end{figure}
\paragraph{\anGeom\ Separation gap and Dirichlet energy.} Probes show what information is present. The next two readouts show how the classes are arranged and whether propagation makes them less distinguishable. Following \citet{balef2026onelayer} we compute the separation gap $\Delta_\ell$ between and within classes, and add the Dirichlet energy $E$ (Fig.~\ref{fig:sepgap}). A drop in $E$ means that neighboring nodes have become more alike, so it marks where propagation smooths the representation. $\Delta_\ell$ grows with depth in both groups, so every layer keeps separating the classes. The energy drops within the first two layers on heterophilous graphs ($0.48\to0.28$) and then partly recovers ($0.39$ at layer~5), and it changes little on homophilous graphs, whose features already match the graph. \GP{} shows the same growth without the early drop. In \NP{} the energy stays above this minimum after layer~2.
\begin{takeaway}{Takeaway 3}
Classes separate further with every layer. Message passing smooths the representation only in the first two layers and only on heterophilous graphs, not in deeper ones.
\end{takeaway}

\subsection{A graph logit lens}
\label{sec:lens}\label{sec:preproc}
\paragraph{\anLens\ Graph logit lens.} The readouts so far describe representations. The lens measures when the prediction itself is ready, which is the quantity that a depth rule must choose. With the tuned decoders we measure early-exit accuracy at every layer and define $\ell^\ast(G)$ as the first layer within 95\% of the final value (Fig.~\ref{fig:lens}). When the model performs all of the propagation, $\ell^\ast$ increases with homophily, from $6.9$ layers on heterophilous graphs to $10.0$ on homophilous ones, and its rank order across graphs follows $h$. \GP{}, whose pipeline never smooths, shows the same. Under \NP{}'s standard protocol $\ell^\ast$ no longer varies with $h$, because the tuned pre-smoothing already propagates homophilous graphs by up to four hops. Removing it shifts only the homophilous group, by about as many layers as smoothing steps were removed (Appendix~\ref{app:preproc}, Fig.~\ref{fig:preproc}). The required depth is a property of the graph, and part of it can be moved into preprocessing.
\begin{takeaway}{Takeaway 4}
In both models the prediction is ready earlier on heterophilous graphs than on homophilous ones ($6.9$ vs.\ $10.0$ layers in \NP{}). \NP{}'s standard protocol hides this, because its pre-smoothing propagates before the model does.
\end{takeaway}

\clearpage
\begin{figure}[t]
\centering
\subfigc{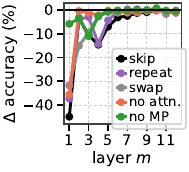}{0.243\textwidth}{\NP{}, homo.}\hfill\subfigc{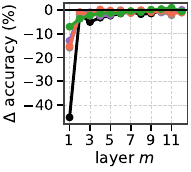}{0.243\textwidth}{\NP{}, hetero.}\hfill\subfigc{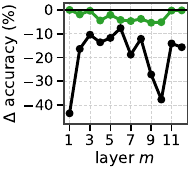}{0.243\textwidth}{\GP{}, homo.}\hfill\subfigc{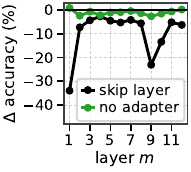}{0.243\textwidth}{\GP{}, hetero.}
\caption{\anAblate\ \textbf{In \NP{}, attention is essential only in layer~1.} Change in final accuracy (\%) when layer $m$ is skipped (black), repeated (purple), swapped (gray), or has one branch zeroed (coral: attention, green: message passing or adapter). \GP{}: skip and adapter only.}
\label{fig:ablation}
\end{figure}
\begin{figure}[t]
\centering
\subfigc{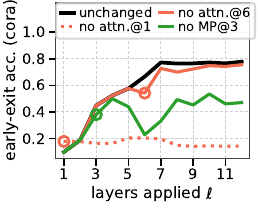}{0.315\textwidth}{Cora: one branch zeroed}\hfill\subfigc{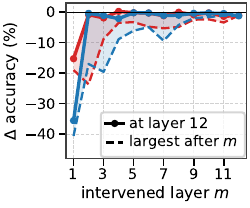}{0.315\textwidth}{attention zeroed at $m$}\hfill\subfigc{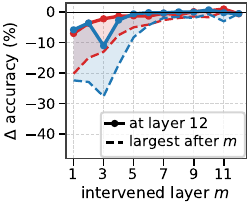}{0.315\textwidth}{message passing zeroed at $m$}
\caption{\anRepair\ \textbf{Later layers undo attention removals, but not early message-passing removals on homophilous graphs.} (a) Early-exit accuracy of the unchanged model (black) and with one branch of one layer zeroed (circle: intervened layer). (b, c) Largest drop at any later layer (dashed) and drop at layer~12 (solid), group means. Shading: what later layers repaired.}
\label{fig:selfrepair}
\end{figure}
\subsection{Branch-wise layer ablation and self-repair}
\label{sec:ablation}
\paragraph{\anAblate\ Layer and branch ablation.} Readouts cannot determine which computations the model needs, so we modify the execution without changing the weights. We skip, repeat or swap layers, or zero one branch of one layer, and measure final accuracy (Fig.~\ref{fig:ablation}). Skipping tests whether a layer is needed at all, and zeroing a branch tests whether the layer needs its attention or its message passing. Skipping layer~1 lowers final accuracy from $69\%$ and $64\%$ to about $20\%$ in the two groups, and zeroing only its attention lowers it to $33\%$ and $48\%$, so labels are transferred from context to query only once, in layer~1. Message passing matters early. Zeroing it at layer~1 costs $5.8\%$ on homophilous and $7.0\%$ on heterophilous graphs. At layer~3 it costs $11.0\%$ and $2.2\%$, and Cora drops from $77.8\%$ to $47.1\%$. Every single-branch removal after layer~4 changes the group means by at most $1.4\%$. Repeating or swapping layers leads to the same conclusion (Appendix~\ref{app:mech}).
\begin{takeaway}{Takeaway 5}
The first layer's attention is essential, because it transfers the labels to the queries. Early message passing also matters, most at layer~3 on homophilous graphs.
\end{takeaway}

\paragraph{\anRepair\ Self-repair.} A small drop in final accuracy cannot distinguish an idle layer from one whose computation is redone by later layers. Only the latter are interchangeable, as looping requires. We zero one branch of layer $m$ and read the tuned decoders at every later layer (Fig.~\ref{fig:selfrepair}). The largest drop after layer $m$ measures the damage, and the drop that remains at layer~12 measures what later layers fail to repair. Attention removed at layer 2 or 3 lowers early-exit accuracy by up to $24\%$, yet by layer~12 it is within $2\%$ of the unchanged model, whereas attention removed at layer~1 is never repaired. Message passing removed in layers 2--4 on homophilous graphs is only partly repaired, and for layer~3 about $40\%$ of the largest drop remains at layer~12.
\begin{takeaway}{Takeaway 6}
Later layers redo a removed attention block's work, so one looped block can replace them. A removed hop is only partly repaired, so the number of hops depends on the graph.
\end{takeaway}

\clearpage
\section{\LNP{} with in-context depth selection}
\label{sec:method}
\S\ref{sec:mech} suggests \emph{looping in context}, in which one block replaces twelve layers and the labeled context determines the number of iterations (\S\ref{sec:arch}--\ref{sec:icds}), and \S\ref{sec:theory} shows why no fixed number is optimal.
\subsection{Why no fixed depth is optimal}
\label{sec:theory}
\begin{proposition}[informal; formal statement and proof sketch in Appendix~\ref{app:proof}]\label{prop:snr}
Let $G$ be a two-class cSBM~\citep{deshpande2018contextual} with homophily $h$ and expected degree $d$, with Gaussian node features whose class means are at $\pm\mu$ noise standard deviations, and let $\mathrm{SNR}_k$ be the class separability of $\hat A^kX$ after $k$ propagation steps. With $\lambda:=2h-1$ and $\kappa:=|\lambda|\sqrt d$,
\begin{equation}
\mathrm{SNR}_k\;=\;\frac{2\mu\,\kappa^{k}}{\sqrt{1+\mu^{2}(1-\lambda^2)\sum_{j<k}\kappa^{2j}}}\,\big(1+o(1)\big)
\label{eq:snr}
\end{equation}
below the mixing depth. With $\kappa_c:=\sqrt{1+\mu^2(1-\lambda^2)}$, (i) if $\kappa<\kappa_c$ the best depth is $k=0$, (ii) if $\kappa>\kappa_c$, $\mathrm{SNR}_k$ increases with $k$ until the graph mixes, and (iii) for any prior spanning both regimes, every fixed $k$ has lower expected separability than the best $k$ chosen per graph.
\end{proposition}
Each propagation step scales the class-mean component by $2h-1$ and shrinks the feature noise by $1/\sqrt d$, as \citet{baranwal2021graph} show for a single step, but it also adds graph noise, the sum in the denominator of Eq.~(\ref{eq:snr}). Thus, whether a step is beneficial depends only on $\kappa$ (\S\ref{sec:exp}, Fig.~\ref{fig:loop}c,\,d).

\subsection{Architecture and training}
\label{sec:arch}
\LNP{} replaces the $L=12$ distinct layers with a single block $f_\theta$ applied $T$ times, $H^{(t+1)}=f_\theta(H^{(t)},A)$. We call each application an \emph{iteration} and the construction \emph{looping}. Sharing the block gives $2.97$M parameters against $29.0$M, one tenth rather than one twelfth because the encoder and decoder are not looped. We attach the shared decoder to every iteration and minimize the average per-iteration PFN loss,
\begin{equation}
\mathcal{L}(\theta)=\mathbb{E}_{D\sim p(D)}\Big[\tfrac{1}{T}\sum_{t=1}^{T}\mathrm{CE}\big(\mathrm{dec}(H^{(t)}),\,y_{\text{test}}\big)\Big],
\end{equation}
so that every iteration produces a calibrated prediction. Training uses \NP{}'s prior, schedule and compute (30 epochs $\times$ 1024 steps, $T=12$; about 9 GPU-hours on one A6000). This one-layer block looped twelve times is \LoopA{}. We also train a two-layer block looped six times (\LoopB{}, $5.33$M) and, as a control, a one-layer model without looping (\NPone). The main results use one training run per model, and Appendix~\ref{app:seeds} reports two more seeds for the looped models.

\subsection{In-context depth selection (ICDS)}
\label{sec:icds}
Because every iteration yields a prediction, $T$ can be chosen without gradients. Given a graph with labeled context $V_{\text{train}}$, we hold out a fraction $q=0.2$ of $V_{\text{train}}$ as pseudo-queries, run the looped block for $T_{\max}$ iterations with the remaining context, and score each iteration by accuracy on the held-out nodes, or by ROC-AUC on the four graphs where every depth predicts the majority class (Appendix~\ref{app:questions}). $\hat{T}$ is the argmax of the curve averaged over 20 random splits (ties favor the smaller $T$), and the final prediction uses the full context at depth $\hat{T}$. The real query nodes \emph{stay in the sequence} as unlabeled rows. They are valid in-context input (features and edges without labels), and removing them leads to too small a depth on sparsely labeled homophilous graphs (Appendix~\ref{app:loop}). \S\ref{sec:exp} uses the same rule to select, jointly with $T$, the number $g$ of iterations that retain message passing. ICDS adds no parameters and costs $20\,T_{\max}$ block applications once per graph (2.7\,s on the median graph), after which prediction is 2.2 times faster than with \NPL{} on the median graph (Appendix~\ref{app:loop}). ICDS amounts to cross-validating one hyperparameter \emph{within} the forward pass of a PFN.

\begin{table}[t]
\centering\small
\caption{Accuracy (\%) on the 23 benchmarks and ROC-AUC on the four majority-level graphs (Appendix~\ref{app:questions}), mean $\pm$ std over three splits. \LoopA{} and \LoopB{} at their training depth (fixed $T$), with ICDS, and at the depth chosen with test labels (oracle $T$, gray, unranked). Schedule: message passing in the first $g$ iterations only (\S\ref{sec:exp}). Best bold, second underlined.}
\label{tab:main}
\IfFileExists{figs/table1_compact_arxiv.tex}{\renewcommand{\arraystretch}{1.15}\resizebox{\textwidth}{!}{\begin{tabular}{lccccccccc}
\toprule
 & \multicolumn{2}{c}{\NP{}} & \multicolumn{2}{c}{\LoopA{}$\times$12} & \multicolumn{2}{c}{\LoopB{}$\times$6} & \LoopA{} & \multicolumn{2}{c}{\LoopA{} + schedule} \\
\cmidrule(lr){2-3}\cmidrule(lr){4-5}\cmidrule(lr){6-7}\cmidrule(lr){8-8}\cmidrule(lr){9-10}
Graphs & 12L & 1L & fixed $T$ & ICDS & fixed $T$ & ICDS & oracle $T$ & ICDS & oracle \\
Params (M) & 29.0 & 2.97 & 2.97 & 2.97 & 5.33 & 5.33 & 2.97 & 2.97 & 2.97 \\
\midrule
\multicolumn{10}{l}{\textit{Standard (\NP{} $k$)}} \\
All (23) & \underline{64.6$\pm$0.7} & 39.0$\pm$1.6 & 61.8$\pm$0.2 & 64.0$\pm$0.2 & 63.0$\pm$0.3 & \underline{64.6$\pm$0.3} & \textcolor{gray}{65.4$\pm$0.2} & \textbf{64.8$\pm$0.2} & \textcolor{gray}{67.4$\pm$0.0} \\
Homophilous (13) & 68.5$\pm$0.9 & 37.1$\pm$1.0 & 67.5$\pm$0.4 & \underline{69.6$\pm$0.2} & 69.3$\pm$0.2 & \textbf{70.5$\pm$0.7} & \textcolor{gray}{70.6$\pm$0.4} & 68.7$\pm$0.7 & \textcolor{gray}{71.4$\pm$0.6} \\
Heterophilous (10) & \underline{59.5$\pm$0.4} & 41.4$\pm$2.3 & 54.3$\pm$0.3 & 56.8$\pm$0.6 & 54.8$\pm$0.5 & 57.0$\pm$0.4 & \textcolor{gray}{58.6$\pm$0.2} & \textbf{59.7$\pm$1.1} & \textcolor{gray}{62.1$\pm$0.8} \\
\midrule
\multicolumn{10}{l}{\textit{No smoothing ($k{=}0$)}} \\
All (23) & \underline{62.0$\pm$0.5} & 36.1$\pm$1.0 & 60.2$\pm$0.1 & 61.7$\pm$0.4 & 61.5$\pm$0.7 & \textbf{62.7$\pm$0.5} & \textcolor{gray}{63.5$\pm$0.2} & \textbf{62.7$\pm$0.5} & \textcolor{gray}{64.8$\pm$0.5} \\
Homophilous (13) & 66.0$\pm$0.7 & 33.5$\pm$0.3 & 65.8$\pm$0.1 & 66.5$\pm$0.1 & \underline{67.9$\pm$0.8} & \textbf{68.0$\pm$0.6} & \textcolor{gray}{68.2$\pm$0.2} & 66.6$\pm$0.2 & \textcolor{gray}{68.2$\pm$0.3} \\
Heterophilous (10) & \underline{56.8$\pm$0.3} & 39.5$\pm$2.2 & 53.0$\pm$0.3 & 55.4$\pm$0.8 & 53.1$\pm$0.7 & 55.9$\pm$0.3 & \textcolor{gray}{57.4$\pm$0.3} & \textbf{57.7$\pm$1.0} & \textcolor{gray}{60.2$\pm$0.7} \\
\bottomrule
\end{tabular}}}{\figplaceholder{12}{3}}
\end{table}
\begin{figure}[t]
\centering
\subfigc{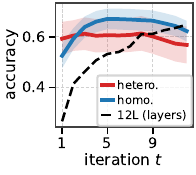}{0.243\textwidth}{accuracy per iteration}\hfill\subfigc{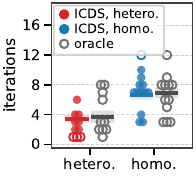}{0.243\textwidth}{chosen depth}\hfill\subfigc{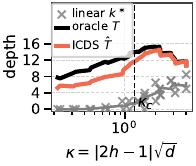}{0.243\textwidth}{cSBM: depth vs.\ $\kappa$}\hfill\subfigc{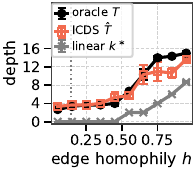}{0.243\textwidth}{syn-Cora: depth vs.\ $h$}
\caption{\textbf{The chosen depth follows the graph.} (a, b) \LoopB{} on the benchmarks without smoothing, mean $\pm$ s.e., with \NPL{}'s early exit dashed in (a). (c, d) \LoopA{} on cSBM, with the dashed line at $\kappa_c$, and on syn-Cora, mean $\pm$ s.e.\ over three rewirings. Other panels in Appendix~\ref{app:loop}.}
\label{fig:loop}
\end{figure}
\section{Experiments}
\label{sec:exp}
\paragraph{Setup.}
Datasets, splits and the single-pass configuration follow \S\ref{sec:mech}, under both preprocessing conditions. Table~\ref{tab:main} reports \NPL{}, the one-layer control \NPone{}, and \LNP{} in its two forms, \LoopA{} and \LoopB{}, at their training depth (fixed $T$, 12 and 6 iterations), with ICDS, and with an \emph{oracle} that selects per graph the depth maximizing test accuracy. The last two columns are discussed below, and Appendices~\ref{app:mech} and~\ref{app:loop} report per-dataset results and other depth rules. Results with the official ensembles are in Appendix~\ref{app:ensemble}.

\paragraph{One block is nearly sufficient.}
Under the standard protocol ICDS brings \LoopA{} to $64.0\%$ and \LoopB{} to $64.6\%$, compared with $64.6\%$ for \NPL{}, and the oracle depth brings \LoopA{} to $65.4\%$ (Table~\ref{tab:main}) and \LoopB{} to $66.3\%$. The looped models are limited by the choice of depth.

\paragraph{Looping is a training-time property.}
\NPone{} has the same $2.97$M parameters as \LoopA{} but was trained without looping. It reaches $39.0\%$. Looping it at inference drives its accuracy below $1\%$ by $t{=}6$ (Fig.~\ref{fig:loop_app}j). The trained looped models do not collapse. Their accuracy levels off by the training depth and then declines slowly (Fig.~\ref{fig:loop}a). This is the ``overthinking'' of recurrent networks~\citep{bansal2022recall}, explained here by the extra smoothing hop of each iteration (Fig.~\ref{fig:loop_energy}).

\paragraph{ICDS improves the mean score.}
Under the standard protocol ICDS raises the mean score of \LoopA{} from $61.8\%$ at the training depth to $64.0\%$ and that of \LoopB{} from $63.0\%$ to $64.6\%$ (Wilcoxon $p{<}10^{-6}$ and $0.001$ over $69$ graph--split pairs). Without smoothing the gains are similar and come from the heterophilous graphs, where the training depth over-propagates.

\paragraph{Does the selected depth track homophily?}
Figure~\ref{fig:loop}b plots $\hat{T}$ against $h$ for \LoopB{} without pre-smoothing. The oracle depth increases with $h$, from $4.0$ iterations on the heterophilous graphs to $6.5$ on the homophilous ones, and ICDS follows it with more noise ($4.6$ vs.\ $6.6$, \LoopA{} in Appendix~\ref{app:loop}). The cSBM and syn-Cora results below are less noisy. Under the standard protocol the depth does not vary with $h$, because the pipeline has already propagated the homophilous graphs, as \S\ref{sec:preproc} found for \NPL{}.
\paragraph{On cSBM and syn-Cora the depth follows Proposition~\ref{prop:snr}.} A propagation step scales the class signal by $\kappa=|2h-1|\sqrt d$ but also adds graph noise, so below $\kappa_c$ the best depth is zero and above it the best depth increases with $\kappa$. On two-class cSBM graphs (Fig.~\ref{fig:loop}c) the selected depth jumps at $\kappa_c$ and then rises with $\kappa$, for ICDS and for the oracle alike. On syn-Cora, Cora with its edges rewired to a target homophily (Appendix~\ref{app:proof}), the seven classes place every $h<0.5$ below the threshold, and the selected depth rises with $h$ (Fig.~\ref{fig:loop}d). Choosing the depth in context raises accuracy from $60.2\%$ to $63.2\%$, and from $47.7\%$ to $53.3\%$ on the heterophilous half, where twelve iterations oversmooth.

\paragraph{Why the looped block is less accurate on heterophilous graphs.} The looped models are more accurate than \NPL{} on homophilous graphs and less accurate on heterophilous ones, where under the standard protocol even the oracle depth remains below it (Table~\ref{tab:main}). 
On those graphs the useful computation of \NPL{} is the label transfer of layer~1 and its later message-passing branches are nearly inactive (\S\ref{sec:ablation}), which a shared block cannot express because every iteration propagates. Therefore, we let the block propagate only in its first $g$ iterations and choose $g$ together with $T$. The last column of Table~\ref{tab:main} shows that with an oracle for $T$ and $g$, \LoopA{} is more accurate than \NPL{} in every group. Here $T$ controls the amount of refinement (\emph{how long to think}) and $g$ the receptive field (\emph{how far to look}), and selecting $g$ in context recovers only part of this gain. Appendix~\ref{app:variants} compares variants that limit propagation.

\section{Related work}
\label{sec:related}
\paragraph{Mechanistic studies of depth.} Logit lenses~\citep{nostalgebraist2020logitlens,belrose2023tunedlens} and studies of layer skipping in language models~\citep{sun2025transformerlayers,lad2025stages} analyze depth layer by layer, and \citet{balef2026onelayer} did so for tabular foundation models with a fixed loop of six. We follow their protocol and add a branch-wise ablation, the Dirichlet energy and a homophily probe. The middle-layer redundancy they report holds here only for refinement, because the graph determines how much propagation is needed. We are not aware of a comparable study of a graph foundation model.
\paragraph{Looped and recurrent transformers.} Universal and looped transformers~\citep{dehghani2019universal,giannou2023looped,yang2024looped,saunshi2025latentthoughts} and recurrent reasoning models~\citep{geiping2025huginn,wang2025hrm,jolicoeur2025trm,jeddi2026loopformer,bae2025mor} iterate a shared block, and some of them supervise every iteration, as we do, or allocate more iterations to harder inputs. In our setting an iteration is also a hop, so the useful number of iterations is bounded by the graph and must be selected per graph instead of being scaled (Proposition~\ref{prop:snr}, Fig.~\ref{fig:loop}a).
\paragraph{Choosing the depth.} Adaptive-depth GNNs~\citep{chien2021gprgnn,spinelli2021adaptive,hevapathige2026adaptivedepth} and halting rules~\citep{graves2016act,banino2021pondernet,bae2025mor} learn the depth from training data. ICDS needs no learned selector, because it scores iterations on held-out labels.
\paragraph{Scope.} Our claims concern node classification with PFNs for graphs in the single-pass setting. The mechanistic results are established on \NP{}. The growth of prediction depth with homophily also holds on \GP{}, which we do not loop because its backbone is frozen (Appendix~\ref{app:related}).

\section{Conclusion}\label{sec:conclusion}
We asked how small a PFN for graphs can be and whether its computation can be adapted to the input graph. Depth provides refinement, which a single block can supply, and propagation, whose amount depends on the graph. \LNP{} uses one block whose number of iterations is selected in context. With one-tenth of the parameters, it achieves a mean score of $64.0\%$, compared with $64.6\%$ for \NPL{}, and predicts up to 5.1 times faster once its depth is selected (2.2 times on the median graph).
\textbf{Threats to validity.} The depth ICDS selects follows homophily only without pre-smoothing, and Proposition~\ref{prop:snr} covers the two-class cSBM (Appendix~\ref{app:threats}).
\textbf{Limitations and future work.} ICDS makes a single prediction slower than one of \NPL{}, less so with fewer hold-outs, and can fall below the training depth when labels are few and features are weak (Appendix~\ref{app:lowlabel}). The oracle results for per-node depth and for the branch schedule suggest further gains from adaptive computation, and by letting the labeled context select the number of iterations, this work opens the way for bringing the adaptive computation of looped transformers into PFNs.

\clearpage

\subsection*{Acknowledgments}
This work was partly supported by the Institute for Information \& Communications Technology Planning \& Evaluation (IITP) grant funded by the Korean government (MSIT) (No. RS-2024-00457882, AI Research Hub Project). Jeongwhan Choi was also supported by the KAIST Jang Young Sil Fellow Program (Excellence Track).

\subsection*{AI use statement}
In this work, we used generative AI tools (Claude Code) to help implement our methods, namely the analysis code, the looped models, ICDS and the branch schedule, whose ideas come from the authors. The existing implementations we build on (\NP{}, \GP{} and the cSBM and syn-Cora generators) were chosen and integrated by the authors. We also used these tools to assist in deriving and writing the proof of Proposition~\ref{prop:snr}, whose statement and final proof were decided and written by the authors. The authors designed and ran all experiments, including the branch schedule. We used generative AI tools to help interpret results and to give feedback on the analysis, by summarizing results and identifying missing analyses, which the authors then addressed with their own experiments. We used DeepL, which includes an LLM-based feature, and Google Translate to assist with translation. We have not used generative AI tools to propose hypotheses, since the hypothesis that prediction depth grows with homophily was fixed by the authors before the experiments, or to generate synthetic data sets, since cSBM and syn-Cora come from existing generators. Cleaning or reformatting datasets and qualitative or thematic data analysis are not applicable to this work. Additionally, we used generative AI tools to write and edit code, to create figures and tables, to draft and edit parts of the paper for readability, and to search the literature. We have reviewed all AI-assisted work. The implementation was verified by reproducing the official \NP{} predictions to $10^{-4}$ before any experiment (Appendix~\ref{app:mech}), every number in the paper is produced by our code from saved runs, and the proof was checked by the authors. We take responsibility for the final content of this work, including text, claims or artifacts produced with the aid of generative AI.

\subsection*{Ethics statement}
This work uses only public benchmark graphs and synthetic graphs and involves no human subjects. The social and crowdsourcing networks among the benchmarks were released in anonymized form by their creators, and we use them as distributed. We do not foresee strongly negative societal impacts specific to this work. As a general method for node classification, it carries the same risks as the applications in which it is used. A looped block requires one-tenth of the parameters of the model it replaces, which reduces the memory required to store a PFN for graphs but not the compute required to train it, although ICDS adds computation at inference time (Appendix~\ref{app:threats}).

\subsection*{Reproducibility statement}
Our code is available at \url{https://github.com/jeongwhanchoi/looped-nodepfn}. It contains the looped model, ICDS, the code to pretrain the looped models, and the code of the layer-wise analysis in \S\ref{sec:mech}. It also contains the checkpoints of \LoopA{}, \LoopB{} and \NPone{} and the per-graph results behind Table~\ref{tab:main}, and it evaluates every column of the table under both preprocessing conditions on all three splits. \NPL{} is the public checkpoint of \citet{choi2026nodepfn}. Our analysis runs on the public \NP{} code and reproduces its official predictions to $10^{-4}$ before any experiment (Appendix~\ref{app:mech}). The architecture, training objective and training settings are in \S\ref{sec:arch} and Appendix~\ref{app:loop}, and ICDS is specified in \S\ref{sec:icds}. The benchmarks, splits and both preprocessing conditions are described in \S\ref{sec:mech} and Appendices~\ref{app:mech} and~\ref{app:preproc}, and the synthetic graphs in Appendix~\ref{app:proof}. Appendix~\ref{app:proof} also gives the formal statement and proof sketch of Proposition~\ref{prop:snr} with its assumptions and a numerical check, and Appendix~\ref{app:loop} reports the computational cost. The main results use one training run per model and three data splits, and Appendix~\ref{app:seeds} reports two more seeds.

\clearpage
\bibliography{refs}
\bibliographystyle{iclr2027_conference}

\appendix
\clearpage
\begin{center}{\LARGE\bfseries Appendix}\end{center}
\vspace{2pt}
\startcontents[appendix]
\printcontents[appendix]{l}{1}{\setcounter{tocdepth}{1}}
\vspace{12pt}

\section{\texorpdfstring{Details of the mechanistic study and per-dataset results}{Details of the mechanistic study and per-dataset results}}
\label{app:mech}
\begin{figure}[h]
\centering
\subfigc{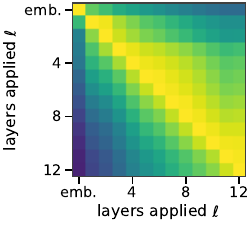}{0.29\textwidth}{homophilous}\hfill\subfigc{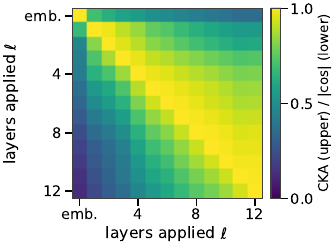}{0.36\textwidth}{heterophilous}\hfill\subfigc{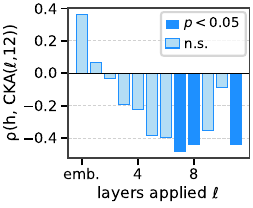}{0.29\textwidth}{correlation with $h$ per layer}
\caption{\anSim\ \textbf{Full similarity matrices.} Layer-wise linear CKA (upper triangle) and mean absolute cosine (lower triangle) between query representations, averaged over (a) homophilous and (b) heterophilous graphs. (c) Spearman correlation between $h$ and $\mathrm{CKA}(\ell,12)$ per layer (filled: $p<0.05$).}
\label{fig:cka}
\end{figure}
\paragraph{PFN objective.}
A PFN $f_\theta$ is trained on datasets $D\sim p(D)$ to minimize $\mathbb{E}_D[-\log q_\theta(y_{\text{test}}\mid x_{\text{test}},D_{\text{train}})]$, and thus approximates the posterior predictive distribution (PPD) of the prior~\citep{muller2022pfn}. At test time a real dataset is passed as context and predictions are produced in one forward pass without gradient updates.
\paragraph{Configuration.} \NPL{} has hidden size $d{=}512$ and 4 attention heads, and its message passing is a one-hop graph convolution~\citep{kipf2017gcn}. Every analysis uses a single forward pass with one ensemble member, no class or feature permutation and the identity preprocessing member. Feature smoothing, truncated SVD, normalization and splits come from the official inference code, whose inputs we intercept rather than re-implement, and our re-implementation of the layers reproduces the official predictions to $10^{-4}$. Single-pass accuracy is below the ensembled numbers reported by \citet{choi2026nodepfn}, and every model is evaluated in this configuration unless stated otherwise. The minesweeper, tolokers, amazon-ratings and questions graphs and the filtered versions of Chameleon and Squirrel are from \citet{platonov2023critical}.
\paragraph{Conventions.} Accuracy is in \%, and a difference between two accuracies is in the same unit. Layers are numbered $1,\dots,12$, and $H^{(0)}$ is the input embedding (``emb.''\ on the axes where it is a meaningful control). $\rho$ is over the 19 informative graphs unless stated, and correlations over all 23 graphs or pooled over graph--split pairs are marked as such. The four majority-level graphs are reported in ROC-AUC in Table~\ref{tab:perdataset}.
\paragraph{Repeat and swap.} Zeroing message passing at layer~3 lowers Cora from $77.8\%$ to $47.1\%$. Repeating layer~1 lowers final accuracy from $68.8\%$ to $31.5\%$ on homophilous graphs and from $63.6\%$ to $50.7\%$ on heterophilous ones, and swapping it with layer~2 lowers them to $37.0\%$ and $47.8\%$. Repeating layer~4 or swapping layers~2--3 lowers homophilous accuracy to $54.5\%$ and $53.8\%$. From layer~6 onward, repeating or swapping layers changes the group means by at most $2.2\%$ (Fig.~\ref{fig:ablation}).
\paragraph{Tuned decoders.} Following \citet{balef2026onelayer}, we train 13 heads, one per state $H^{(0)},\dots,H^{(12)}$, initialized from the model's decoder with the backbone frozen. They are trained for 2k steps on 256 graphs of 1024 nodes drawn from \NP{}'s prior with the training-time sampler (2 to 20 classes, up to 100 features). Trained instead on the context halves of the evaluation graphs, the $H^{(0)}$ head on Cora reaches $72\%$ and $\ell^\ast$ collapses to 0 on 4 of 19 graphs, so the head learns the target task rather than reading the representation.
\paragraph{Majority-level graphs.} deezer, minesweeper, tolokers and questions have single-pass accuracy within $1\%$ of the majority class. Their single-pass ROC-AUC is 0.50, 0.75, 0.71 and 0.63. They are excluded from every accuracy-dependent correlation and drawn hollow.
\paragraph{Threshold sensitivity of $\ell_{\text{rep}}$.} Figure~\ref{fig:cka} shows the full similarity matrices. Over all 23 graphs ($\ell_{\text{rep}}$ does not depend on accuracy), $\ell_{\text{rep}}$ rises with $h$ at every CKA threshold and significantly at $0.9$ ($\rho{=}0.33$, $0.48$ and $0.30$ with $p{=}0.13$, $0.02$ and $0.17$ at CKA thresholds $0.8$, $0.9$ and $0.95$), and the threshold-free mean of $\mathrm{CKA}(\ell,12)$ over $\ell<12$ does not vary with $h$ ($\rho{=}-0.22$, $p{=}0.31$).
\paragraph{Per-dataset results.} Table~\ref{tab:perdataset} lists every graph on split~0 under the standard protocol, with \NPL{}, each looped model and the one-layer control at its training depth, with ICDS and with the oracle depth. The four majority-level graphs are reported in ROC-AUC ($^\dagger$).
\begin{table}[h]\centering\scriptsize\setlength{\tabcolsep}{3pt}
\caption{Per-dataset single-pass accuracy (\%; $^\dagger$ROC-AUC) on split~0, standard protocol. Columns are \NPL{}, then \LoopA{}, \LoopB{} and \NPone{} at the training depth (fixed), with ICDS and with the oracle depth, then \LoopA{} with the branch schedule of \S\ref{sec:exp}, $(T,g)$ chosen by ICDS or by an oracle. On the four majority-level graphs ($^\dagger$) ICDS and the oracles select by ROC-AUC (Appendix~\ref{app:questions}). Bold rows are accuracy means over the informative graphs and the ROC-AUC mean over the majority-level graphs.}
\label{tab:perdataset}
\IfFileExists{figs/table1.tex}{\begin{tabular}{lcccccccccccc}
\toprule
 & \NPL{} & \multicolumn{3}{c}{\LoopA{}} & \multicolumn{3}{c}{\LoopB{}} & \multicolumn{3}{c}{\NPone{}} & \multicolumn{2}{c}{\LoopA{} + schedule} \\
\cmidrule(lr){3-5} \cmidrule(lr){6-8} \cmidrule(lr){9-11} \cmidrule(lr){12-13}
Dataset & 12L & fixed & ICDS & oracle & fixed & ICDS & oracle & fixed & ICDS & oracle & ICDS & oracle \\
\midrule
\multicolumn{13}{l}{\textit{Homophilous}} \\
air-brazil & 76.92 & 65.38 & 69.23 & 69.23 & 61.54 & 73.08 & 73.08 & 26.92 & 26.92 & 26.92 & 69.23 & 69.23 \\
air-europe & 51.25 & 47.50 & 47.50 & 48.75 & 45.62 & 46.88 & 48.12 & 32.50 & 32.50 & 32.50 & 47.50 & 52.50 \\
air-usa & 58.02 & 56.22 & 53.69 & 59.28 & 58.74 & 59.10 & 59.46 & 37.84 & 37.84 & 37.84 & 52.07 & 59.28 \\
amazon-computer & 72.96 & 68.70 & 73.95 & 74.93 & 71.89 & 74.38 & 74.38 & 28.17 & 28.17 & 28.17 & 73.95 & 74.93 \\
amazon-photo & 83.82 & 83.87 & 83.15 & 85.39 & 85.37 & 85.53 & 85.66 & 38.93 & 38.93 & 38.93 & 83.15 & 85.85 \\
citeseer & 60.70 & 62.50 & 65.20 & 65.20 & 67.70 & 68.10 & 68.40 & 25.40 & 25.40 & 25.40 & 65.30 & 65.30 \\
coauthor-cs & 55.20 & 74.49 & 77.75 & 77.75 & 72.81 & 82.82 & 82.82 & 26.16 & 26.16 & 26.16 & 77.75 & 77.75 \\
coauthor-physics & 92.74 & 91.46 & 92.00 & 93.18 & 92.78 & 92.95 & 92.95 & 40.75 & 40.75 & 40.75 & 92.00 & 93.18 \\
cora & 79.60 & 77.80 & 79.10 & 79.80 & 75.30 & 77.00 & 79.50 & 33.70 & 33.70 & 33.70 & 74.90 & 79.80 \\
dblp & 71.72 & 64.04 & 71.78 & 71.78 & 67.94 & 68.86 & 72.82 & 45.21 & 45.21 & 51.01 & 67.75 & 71.78 \\
deezer$^\dagger$ & 50.29 & 49.10 & 49.44 & 49.71 & 51.15 & 50.84 & 51.15 & 51.42 & 51.42 & 51.42 & 49.44 & 51.14 \\
pubmed & 77.60 & 73.40 & 74.00 & 74.10 & 75.20 & 73.50 & 75.60 & 50.90 & 50.90 & 50.90 & 72.30 & 76.90 \\
wikics & 75.32 & 68.87 & 70.41 & 70.75 & 75.13 & 75.13 & 75.13 & 27.72 & 27.72 & 27.72 & 70.41 & 70.75 \\
\midrule
\multicolumn{13}{l}{\textit{Heterophilous}} \\
actor & 31.84 & 29.54 & 31.32 & 32.70 & 27.17 & 33.22 & 33.22 & 24.08 & 24.08 & 24.08 & 34.21 & 34.41 \\
amazon-ratings & 43.95 & 41.25 & 43.67 & 44.21 & 43.02 & 44.44 & 44.44 & 41.42 & 41.42 & 41.42 & 43.67 & 44.21 \\
chameleon & 45.88 & 47.94 & 46.91 & 50.00 & 40.72 & 39.69 & 42.78 & 29.90 & 25.77 & 29.90 & 46.91 & 50.00 \\
cornell & 70.27 & 54.05 & 62.16 & 64.86 & 67.57 & 59.46 & 67.57 & 29.73 & 29.73 & 29.73 & 54.05 & 70.27 \\
minesweeper$^\dagger$ & 74.87 & 79.24 & 80.19 & 80.52 & 79.12 & 78.80 & 79.12 & 68.37 & 68.37 & 68.37 & 82.64 & 82.64 \\
questions$^\dagger$ & 62.74 & 43.46 & 49.53 & 49.53 & 44.86 & 58.67 & 58.67 & 49.44 & 49.44 & 58.19 & 64.04 & 66.33 \\
squirrel & 43.36 & 42.48 & 42.70 & 42.70 & 39.60 & 40.27 & 41.59 & 28.32 & 35.84 & 35.84 & 42.70 & 42.70 \\
texas & 78.38 & 62.16 & 64.86 & 72.97 & 67.57 & 72.97 & 75.68 & 13.51 & 13.51 & 13.51 & 75.68 & 75.68 \\
tolokers$^\dagger$ & 70.96 & 68.46 & 73.85 & 74.03 & 71.68 & 71.97 & 73.41 & 67.55 & 67.55 & 67.55 & 73.85 & 74.03 \\
wisconsin & 78.43 & 70.59 & 70.59 & 72.55 & 66.67 & 66.67 & 72.55 & 37.25 & 37.25 & 37.25 & 70.59 & 80.39 \\
\midrule
\textbf{Avg. homoph.} (12, accuracy) & 71.32 & 69.52 & 71.48 & 72.51 & 70.84 & 73.11 & 73.99 & 34.52 & 34.52 & 35.00 & 70.53 & 73.10 \\
\textbf{Avg. hetero.} (7, accuracy) & 56.02 & 49.72 & 51.74 & 54.28 & 50.33 & 50.96 & 53.98 & 29.17 & 29.66 & 30.25 & 52.54 & 56.81 \\
\textbf{Avg. informative} (19, accuracy) & 65.68 & 62.22 & 64.21 & 65.80 & 63.28 & 64.95 & 66.62 & 32.55 & 32.73 & 33.25 & 63.90 & 67.10 \\
\textbf{Avg. majority-level} (4, ROC-AUC) & 64.72 & 60.06 & 63.25 & 63.45 & 61.70 & 65.07 & 65.58 & 59.20 & 59.20 & 61.38 & 67.49 & 68.53 \\
\bottomrule
\end{tabular}}{\todo{table1.tex}}
\end{table}

\section{\texorpdfstring{Feature pre-smoothing and prediction depth}{Feature pre-smoothing and prediction depth}}
\label{app:preproc}
\begin{figure}[h]
\centering
\subfigc{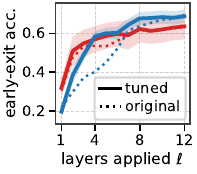}{0.243\textwidth}{\NP{}: accuracy, standard}\hfill\subfigc{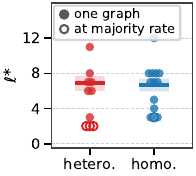}{0.243\textwidth}{\NP{}: $\ell^\ast$, standard}\hfill\subfigc{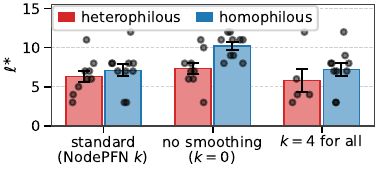}{0.47\textwidth}{$\ell^\ast$ by preprocessing}
\caption{\textbf{Pre-smoothing performs the propagation.} (a, b) The logit lens of Fig.~\ref{fig:lens}a,\,b under the standard protocol, where the two groups coincide and $\ell^\ast$ does not vary with $h$ ($\rho{=}0.13$, $p{=}0.59$). (c) $\ell^\ast$ by group (bars: mean $\pm$ s.e., dots: graphs) under the standard protocol and with $k{=}0$ or $k{=}4$ for every graph. $\ell^\ast$ follows $h$ only with $k{=}0$ ($\rho{=}0.13$, $0.57$ and $0.23$, with $n{=}15$ under $k{=}4$, where four heterophilous graphs fall to the majority class).}
\label{fig:preproc}
\end{figure}

\paragraph{The standard protocol.} \NP{}'s official pipeline smooths the features $k$ times before the model, with $k$ set per dataset. It is four for Cora and Coauthor-Physics, three for the Amazon and DBLP graphs and zero for the WebKB, Actor and Chameleon graphs, so $k$ itself rises with $h$ ($\rho{=}0.75$ over all 23 graphs, $p{<}10^{-4}$). The public \GP{} evaluation~\citep{eremeev2026graphpfn,platonov2026fairgfm} tunes only optimizer settings per dataset and has a fixed message-passing depth.

\paragraph{Removing the pre-smoothing.} We rerun the logit lens with the same $k$ for every graph (Figs.~\ref{fig:lens} and~\ref{fig:preproc}). With $k{=}0$ the model performs all of the propagation, and the prediction holds. $\ell^\ast$ rises with $h$ on each of the three splits ($\rho{=}0.57$, $0.62$ and $0.51$, $p\le0.03$ each, and $0.56$ with $p{<}10^{-4}$ pooled over the 57 informative graph--split pairs), from $7.0$ layers on heterophilous graphs to $9.5$ on homophilous ones on average over the splits. Under the standard protocol it does not vary with $h$ on any split ($\rho{=}0.13$, $0.00$ and $0.17$). On split~0, $\ell^\ast$ increases by $2.9$ layers on average over the 14 informative graphs that the standard protocol smooths, for $2.6$ removed smoothing steps. Only two of these graphs are heterophilous, amazon-ratings and squirrel, and their $\ell^\ast$ does not change.

\paragraph{Too much smoothing.} With $k{=}4$ for every graph $\ell^\ast$ again does not follow $h$, and four heterophilous graphs drop to majority-class accuracy, so the model cannot undo smoothing applied before it.

\paragraph{The official pipeline.} The official pipeline (32-member ensemble with class and feature permutations, five splits) shows the same effect. Setting $k{=}0$ lowers Cora from $82.1\%$ to $76.2\%$ and DBLP from $77.4\%$ to $68.8\%$. PubMed, whose protocol $k$ is two, changes only within noise ($78.6\%$ to $79.7\%$), and Texas, whose $k$ is already zero, is unchanged ($74.6\%$). Thus, the pre-smoothing supplies propagation that the fixed-depth model does not, which accounts for several percent of accuracy on homophilous graphs.

\paragraph{The same dependence in \GP{}.} \GP{}'s pipeline does no pre-smoothing (Appendix~\ref{app:graphpfn}), and the dependence appears under its own protocol. Its lens, a linear probe of the query labels on the target-token state of each layer, reaches 95\% of its final value at $5.1$ layers on heterophilous graphs and $9.6$ on homophilous ones ($\rho{=}0.52$, $p{=}0.032$, $n{=}17$, Fig.~\ref{fig:lens}c,\,d), values that \NP{} reaches only without pre-smoothing.

\begin{figure}[h]
\centering
\subfigc{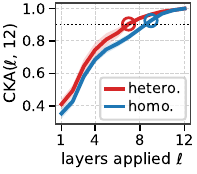}{0.243\textwidth}{CKA to the final layer}\hfill\subfigc{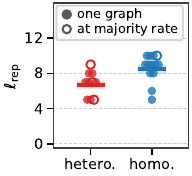}{0.243\textwidth}{$\ell_{\text{rep}}$ by group}\hfill\subfigc{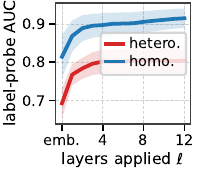}{0.243\textwidth}{label probe}\hfill\subfigc{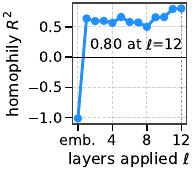}{0.243\textwidth}{homophily probe}\\[2pt]
\subfigc{fig4_a_s0}{0.243\textwidth}{early-exit accuracy}\hfill\subfigc{fig4_b_s0}{0.243\textwidth}{$\ell^\ast$ by group}\hfill\subfigc{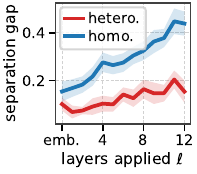}{0.243\textwidth}{separation gap}\hfill\subfigc{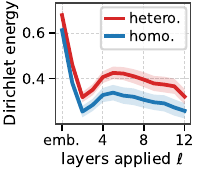}{0.243\textwidth}{Dirichlet energy}
\caption{\NP{} without pre-smoothing ($k{=}0$ for every graph, split~0), in the designs of the main-text figures. $\ell_{\text{rep}}$ (b) and $\ell^\ast$ (f) rise with $h$ ($\rho{=}0.60$, $p{=}0.003$ over all 23 graphs, and $\rho{=}0.57$, $p{=}0.011$ over the informative graphs).}
\label{fig:part1_s0}
\end{figure}

\paragraph{The readouts of \S\ref{sec:mech} without pre-smoothing.} Figure~\ref{fig:part1_s0} repeats the \NP{} panels of Figs.~\ref{fig:repdepth} and~\ref{fig:sepgap} with $k{=}0$ for every graph (split~0), together with the lens panels of Fig.~\ref{fig:lens}a,\,b. The main changes are those that \S\ref{sec:preproc} predicts. The AUC of the label probe is lower at the input, $0.69$ on heterophilous and $0.81$ on homophilous graphs, and increases most in layer~1. The homophily probe explains $64\%$ of the variance of $h$ after layer~1 ($80\%$ at its peak), and the Dirichlet energy still drops in the first two layers on heterophilous graphs. It now also drops on homophilous graphs, whose features are no longer smoothed. The prediction depth now follows $h$ (panels e, f). The representation-convergence depth $\ell_{\text{rep}}$ follows it in the same direction, $6.8$ layers on heterophilous against $8.6$ on homophilous graphs (panel b), but its dependence on $h$ changes much less than that of $\ell^\ast$ ($\rho{=}0.48$ under the standard protocol, $0.48$ after partialling out $k$, $0.60$ with $k{=}0$, over all 23 graphs), consistent with it measuring a different quantity.

\section{GraphPFN}
\label{app:graphpfn}
\paragraph{Setup.} \GP{}-1.3 \citep{eremeev2026graphpfn} wraps each of the 12 layers of a frozen LimiX-16M with a graph-attention module and an MLP, both residual and zero-initialized at the start of its pretraining, and only these adapters were trained. We run the released checkpoint through its own inference pipeline (standardized features, no PCA, no smoothing, the graph made simple and bidirected) with a single ensemble member and no feature or class permutation, on the same split~0 as \S\ref{sec:mech}. Three graphs are excluded. The graph coauthor-cs has 15 classes and \GP{} requires at least two ensemble members above ten classes, and coauthor-physics and questions exceed GPU memory because LimiX tokenizes every feature of every node. Texas and deezer are at or below the majority rate for a single member (the ten-member ensemble recovers Texas, $70\%$) and are shown hollow and excluded from correlations, leaving $n=17$.

\paragraph{Readout.} LimiX reads its prediction from a target-token column. For query rows that token starts as a constant ``missing target'' embedding and only acquires the prediction through attention over rows and features. Therefore, \GP{}'s own decoder yields no usable prediction before layer~10 (Fig.~\ref{fig:lens}c), and a label-free affine translator to the final layer (the tuned lens of \citealp{belrose2023tunedlens}, fitted leave-one-graph-out) is unstable on these states. We instead use a two-fold linear probe of the query labels on the target-token state of each layer, fitted and scored on disjoint halves of the query nodes of the same graph, and define $\ell^\ast$ on its curve. On \NP{} the analogous probe already has a high AUC at the input embedding (Fig.~\ref{fig:probe}c), because the query representation starts from the node features. \NP{}'s attention transfers labels to the query representation in one step, whereas LimiX accumulates them.

\paragraph{Interventions.} Figure~\ref{fig:ablation}c,\,d gives final accuracy when a whole wrapped layer is skipped or only its graph adapter is zeroed (the residual stream is kept), averaged over the informative graphs of each group. As in \NP{}, skipping layer~1 lowers accuracy from $67.3\%$ to $23.7\%$ on homophilous graphs and from $62.4\%$ to $28.5\%$ on heterophilous ones. LimiX has a second essential region at layers 9--10, where skipping a layer lowers homophilous accuracy to $40.1\%$ and $29.6\%$ and heterophilous accuracy to $39.4\%$ and $49.0\%$, and skipping any middle layer lowers accuracy (by 3 to $19\%$). Zeroing a single graph adapter lowers accuracy by at most $5.3\%$, and the losses sum to $32\%$ on homophilous and $12\%$ on heterophilous graphs, mostly in layers 4--10. Thus, as in \NP{}, propagation is a modest and homophily-weighted addition to a label-transfer backbone, but it is spread over layers 4--10 instead of concentrated in the early layers, consistent with adapters trained on a frozen backbone.

\paragraph{Dirichlet energy.} The Dirichlet energy of the target-token states stays flat across layers in both groups (Fig.~\ref{fig:sepgap}d), with none of the early drop that \NP{}'s message passing produces on heterophilous graphs, consistent with a graph branch whose effect is spread across layers.
\begin{figure}[h]
\centering
\subfigc{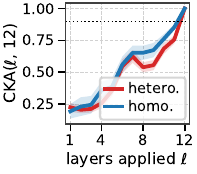}{0.243\textwidth}{CKA to the final layer}\hfill\subfigc{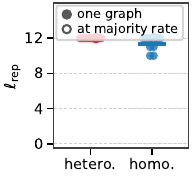}{0.243\textwidth}{$\ell_{\text{rep}}$ by group}\hfill\subfigc{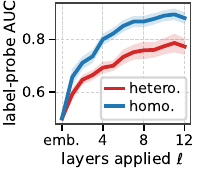}{0.243\textwidth}{label probe}\hfill\subfigc{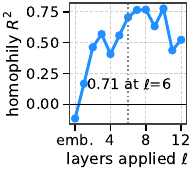}{0.243\textwidth}{homophily probe}
\caption{\GP{}, same designs as Fig.~\ref{fig:repdepth}. (a) CKA between each layer's target-token representation and the final one, group mean $\pm$ s.e. (b) $\ell_{\text{rep}}$ by group, which does not vary with $h$ ($\rho{=}-0.13$, $p{=}0.62$, $n{=}17$), so the representations keep changing until the last layer. (c) Query-label probe per layer, which rises over all twelve layers because LimiX accumulates label information instead of transferring it once. (d) Homophily probe, which explains $70\%$ of the variance of $h$ by layer~3. Lens and ablation panels are in Figs.~\ref{fig:lens} and~\ref{fig:ablation}.}
\label{fig:graphpfn_abl}
\end{figure}

\section{Mechanistic findings and GNN theory}
\label{app:gnntheory}
In \NP{} the message-passing branch behaves as GNN theory predicts, and the attention branch shows two behaviors that this theory does not predict. In \GP{} the prediction depth also grows with homophily, but the labels accumulate over the layers instead of arriving in the first one (Appendix~\ref{app:graphpfn}).

\paragraph{Message passing.} Each layer adds one hop~\citep{xu2018jknet}, and the useful number of hops depends on the graph~\citep{wu2023nonasymptotic,keriven2022nottoolittle}. \NP{} behaves in the same way, although it was never trained on the target graph. On homophilous graphs, later layers only partly repair a removed hop. Without pre-smoothing, the prediction is ready at a deeper layer when homophily is higher.

\paragraph{Early label transfer.} In label propagation, labels move one hop per layer, so reaching distant labels needs more layers~\citep{wang2021lpa}. In \NP{} the attention of the first layer sends the labels to every query node regardless of graph distance, and its removal is never repaired. One layer is enough to transport the labels.

\paragraph{Repair after removal.} If each layer added new information, removing a later layer would lose it. In \NP{}, attention removed at layer 2 or 3 is repaired to within $2\%$ by layer~12. Such repair has been reported for language models~\citep{mcgrath2023hydra,rushing2024selfrepair,lad2025stages} and tabular PFNs~\citep{balef2026onelayer}. To our knowledge, it has not been reported for graph models. This suggests that later attention mostly refines the representation.

\paragraph{Pre-smoothing.} SGC and APPNP~\citep{wu2019sgc,gasteiger2019appnp} separate propagation from the learned transformation. In \NP{}, the tuned pre-smoothing also moves propagation out of the model, which hides the dependence of depth on homophily (Appendix~\ref{app:preproc}).

\paragraph{Consequences for looping.} Later layers repeat a similar refinement, so one block can be looped, and ICDS selects the number of iterations for each graph. In \NPL{} the later layers propagate little and undo part of the early smoothing (Fig.~\ref{fig:part1_s0}h). The looped block propagates in every iteration and keeps smoothing (Fig.~\ref{fig:loop_energy}), which is consistent with its loss on heterophilous graphs.

\section{Proof of Proposition 1}
\label{app:proof}
\paragraph{Setting.} Nodes $i\in[n]$ carry balanced labels $y_i\in\{\pm1\}$. Edges are independent, $A_{ij}\sim\mathrm{Bern}(p)$ if $y_i=y_j$ and $\mathrm{Bern}(q)$ otherwise, with $p,q$ depending on $n$ so that the expected degree $d=\tfrac n2(p+q)$ satisfies $d=\omega(\log n)$ and $d=n^{o(1)}$. The homophily is $h=p/(p+q)$, and we write $\lambda:=2h-1=(p-q)/(p+q)\in[-1,1]$ and $\kappa:=|\lambda|\sqrt d$. Features are $x_i=\mu\,y_i u+z_i$ with $u$ a fixed unit vector and $z_i\sim\mathcal N(0,I_F)$ independent of the graph, so that along $u$ the raw class means are $\pm\mu$ and the raw within-class standard deviation is $1$. We propagate with the random-walk normalization $\hat A=D^{-1}A$. The symmetric normalization with self-loops used by the pipeline (\S\ref{sec:mech}) has the same two leading eigenvectors and replaces $\lambda$ by $\lambda_d:=(d\lambda+1)/(d+1)=\lambda+O(1/d)$, which is absorbed in the $o(1)$ below (but see Remark~(b)). This is the contextual SBM of \citet{deshpande2018contextual} in the regime studied by \citet{baranwal2021graph}.

For a depth $k$ let $H_k=\hat A^kX$ and $\pi_i^{(k)}:=\langle (H_k)_i,u\rangle$ be the projection of node $i$'s representation on the class-mean direction. Define
\[
\mathrm{SNR}_k\;:=\;\frac{\big|\mathbb E[\pi_i^{(k)}\mid y_i=+1]-\mathbb E[\pi_i^{(k)}\mid y_i=-1]\big|}{\sqrt{\mathrm{Var}[\pi_i^{(k)}\mid y_i]}},\qquad\text{so }\mathrm{SNR}_0=2\mu,
\]
where expectation and variance are over the graph and the features. Since $u$ is a fixed linear readout, $\mathrm{SNR}_k$ lower-bounds the Fisher discriminant ratio of the best linear readout of $H_k$. It is the quantity computed numerically in Fig.~\ref{fig:prop1} (there $u$ is estimated from the realized class means).

\paragraph{Proposition 1 (formal).} Fix $\mu>0$ and $k\ge1$ with $d^{k}=o(n)$ and let $S_k:=\sum_{j=0}^{k-1}\kappa^{2j}$, $\nu^2:=\mu^2(1-\lambda^2)$. Then, as $n\to\infty$,
\[
\mathrm{SNR}_k=\frac{2\mu\,\kappa^{k}}{\sqrt{1+\nu^{2}S_k}}\,\big(1+o(1)\big).
\]
Consequently, with $\kappa_c=\sqrt{1+\nu^2}$, (i) if $\kappa<\kappa_c$ then $\mathrm{SNR}_k<\mathrm{SNR}_0$ for every $k\ge1$, (ii) if $\kappa>\kappa_c$ then $\mathrm{SNR}_{k+1}>\mathrm{SNR}_k$ for every $k\ge0$ (within the range $d^{k+1}=o(n)$), with $\mathrm{SNR}_k\to2\sqrt{(\kappa^2-1)/(1-\lambda^2)}$ when $|\lambda|<1$, and (iii) every fixed $k$ satisfies $\mathbb E_{(h,d)\sim\mathcal P}[\mathrm{SNR}_k]<\mathbb E_{(h,d)\sim\mathcal P}[\max_j\mathrm{SNR}_j]$ for a prior $\mathcal P$ whose support meets both $\{\kappa<\kappa_c\}$ and $\{\kappa>\kappa_c\}$ with positive mass, where $j$ ranges over the depths at which the formula holds.

\paragraph{Relation to prior analyses.} \citet{wu2023nonasymptotic} analyze a linear GNN on the two-class CSBM with $p>q$ and show that the optimal number of propagation steps is finite, and \citet{keriven2022nottoolittle} shows on latent-space random graphs that a finite, nonzero amount of smoothing is optimal. Proposition~\ref{prop:snr} differs in two respects. It gives in closed form the boundary $\kappa=\kappa_c$, in homophily and degree, between graphs where no propagation is best and graphs where propagation helps, and it covers heterophilous graphs ($p<q$) through $|\lambda|$. Its claim (iii) turns this into a statement about a prior over graphs, which is what matters for a PFN that must serve many graphs with one model.

\paragraph{Rigorous and heuristic steps.} Given the stated scaling, three parts of the argument are rigorous. These are the one-step mean and variance of the signal (delta method with concentrated degrees), the operator-norm bound on $N$~\citep{lei2015consistency}, and claims (i) to (iii), which follow exactly from the displayed formula. Three steps are heuristic. These are discarding the words of $(M+N)^ky$ in which $M$ acts after $N$, treating the terms $\xi^{(j)}$ as uncorrelated, and the tree-like approximation of the $k$-hop neighborhoods for the noise term. The numerical check below tests the formula where these approximations matter. The multi-class case in Remark~(d) is an argument rather than a proof, and syn-Cora tests it empirically.

\paragraph{Proof sketch.} The argument has three steps. First, the class-mean signal after $k$ steps is $\lambda^k$ times the original plus graph noise that shrinks by $1/\sqrt d$ per step (which gives the numerator and the $\nu^2S_k$ term). Second, the feature noise shrinks by $1/\sqrt d$ per step as long as the $k$-hop neighborhoods are tree-like (the leading $1$ in the denominator). Third, the ratio of consecutive $\mathrm{SNR}_k$ then depends on $\kappa$ alone, which gives the threshold. Decompose $H_k=\mu\,(\hat A^ky)\,u^{\!\top}+\hat A^kZ$ with $Z$ the noise matrix; along $u$,
\[
\pi_i^{(k)}=\mu\,(\hat A^ky)_i+(\hat A^k\zeta)_i,\qquad \zeta:=Zu\sim\mathcal N(0,I_n),
\]
and the two terms are independent. We treat the signal $(\hat A^ky)_i$ and the noise $(\hat A^k\zeta)_i$ separately.

\emph{One step of signal.} For node $i$ let $D^{+}_i$ and $D^{-}_i$ be its numbers of same- and other-class neighbors, $D^{+}_i\sim\mathrm{Bin}(\tfrac n2,p)$, $D^{-}_i\sim\mathrm{Bin}(\tfrac n2,q)$, independent. Then $(\hat Ay)_i=y_i\,(D^{+}_i-D^{-}_i)/(D^{+}_i+D^{-}_i)$. Its mean is $\lambda y_i\,(1+O(1/d))$, and by the delta method (the degrees concentrate because $d=\omega(\log n)$) its variance is
\[
\Big(\frac{2(1-h)}{d}\Big)^2 dh+\Big(\frac{2h}{d}\Big)^2 d(1-h)=\frac{4h(1-h)}{d}=\frac{1-\lambda^2}{d}.
\]
The degree normalization cancels the common fluctuation of $D^{+}_i+D^{-}_i$, which is why the one-step graph noise is $(1-\lambda^2)/d$ rather than $1/d$ and vanishes as $|\lambda|\to1$; \citet{baranwal2021graph} obtain the same one-step quantities.

\emph{$k$ steps of signal.} Write $\hat A=M+N$ with $M:=\mathbb E[\hat A]$ and $N:=\hat A-M$. Up to $O(1/d)$ corrections $M$ has rank two, $M\mathbf 1=\mathbf 1$ and $My=\lambda y$, and $\|N\|_{\mathrm{op}}=O(1/\sqrt d)$ with high probability \citep{lei2015consistency}. Expand $\hat A^ky=(M+N)^ky$ into $2^k$ words. $Ny$ is centered with per-coordinate standard deviation $\Theta(\sqrt{(1-\lambda^2)/d})$ (the one-step computation) and is nearly orthogonal to $\mathbf 1$ and $y$, so applying $M$ to any word that already contains an $N$ produces a vector of per-coordinate size $O(1/\sqrt{nd})$, which is negligible. The surviving words are $N^jM^{k-j}y=\lambda^{k-j}N^jy$, $j=0,\dots,k$. For $d^k=o(n)$ the $k$-step neighborhoods are tree-like, so $(N^jy)_i$ has mean $O(1/d)$, standard deviation $\Theta\big(\sqrt{1-\lambda^2}\,d^{-j/2}\big)$, and the different $j$ are uncorrelated to leading order. Hence, conditionally on $y_i$,
\[
(\hat A^ky)_i=\lambda^k y_i+\sum_{j=1}^{k}\lambda^{k-j}\,\xi^{(j)}_i,\qquad \mathbb E\,\xi^{(j)}_i=O(1/d),\quad \mathrm{Var}\,\xi^{(j)}_i=\frac{1-\lambda^2}{d^{\,j}}\,(1+o(1)),
\]
so the class-mean separation of $\pi^{(k)}$ is $2\mu|\lambda|^k(1+O(k/d))$ and the graph-induced within-class variance is $\mu^2(1-\lambda^2)\sum_{j=1}^k\lambda^{2(k-j)}d^{-j}(1+o(1))=\nu^2d^{-k}S_k\,(1+o(1))$, using $\lambda^2=\kappa^2/d$.

\emph{Noise.} Conditionally on the graph, $(\hat A^k\zeta)_i\sim\mathcal N\big(0,\|(\hat A^k)_{i\cdot}\|_2^2\big)$. For $d^k=o(n)$ the $k$-step neighborhood of $i$ is tree-like with $\Theta(d^k)$ leaves each of weight $\Theta(d^{-k})$, so $\|(\hat A^k)_{i\cdot}\|_2^2=d^{-k}(1+o(1))$. Adding the two independent variances and dividing gives the displayed formula since $|\lambda|^k=\kappa^kd^{-k/2}$.

\emph{Consequences.} $\mathrm{SNR}_k^2=4\mu^2\kappa^{2k}/(1+\nu^2S_k)$, so $\mathrm{SNR}_{k+1}^2/\mathrm{SNR}_k^2=\kappa^2(1+\nu^2S_k)/(1+\nu^2S_k+\nu^2\kappa^{2k})$, which exceeds $1$ iff $(\kappa^2-1)(1+\nu^2S_k)>\nu^2\kappa^{2k}$, i.e.\ (using $(\kappa^2-1)S_k=\kappa^{2k}-1$) iff $\kappa^2-1>\nu^2$. The condition does not depend on $k$. For $\kappa>\kappa_c$ the sequence is strictly increasing, with limit $4\mu^2\kappa^{2k}/(\nu^2\kappa^{2k}/(\kappa^2-1))=4(\kappa^2-1)/(1-\lambda^2)$. For $0<\kappa<\kappa_c$ it is strictly decreasing from $\mathrm{SNR}_0=2\mu$, and for $\kappa=0$ it is zero for every $k\ge1$. Claim (iii) follows because the maximizer of $\mathrm{SNR}_k$ is $0$ on one event of positive prior mass and $\ge1$ on another, so every fixed $k$ is suboptimal with positive probability, which gives the strict inequality. \hfill$\square$

\paragraph{Numerical check.} On the cSBM graphs of Fig.~\ref{fig:prop1} ($n{=}1024$, four seeds per cell, $\mu\approx0.72$, and the pipeline's self-loops make $\lambda_d$ the relevant contraction) the threshold rule ``$\arg\max_k\mathrm{SNR}_k=0$ iff $\kappa<\kappa_c$'' holds in $26$ of the $30$ $(h,d)$ cells, and every exception has $\kappa$ within $0.2$ of $\kappa_c$. The one-step formula is within $10\%$ of the measured $\mathrm{SNR}_1$ in $19$ of the $21$ cells with $\kappa>1$ (median error $3\%$). The $k$-step formula is accurate while the $k$-hop neighborhoods are tree-like ($d\ge10$, $\kappa<3$, median error $10\%$ at $k{=}2$), and the measured curves keep the threshold and the monotonicity of Eq.~(\ref{eq:snr}).

\paragraph{syn-Cora.} To test the proposition beyond Gaussian features and two balanced classes, we use a semi-synthetic graph with real features. syn-Cora keeps Cora's node features (after the official truncated SVD to 15 dimensions, with no smoothing), its seven classes and its degree sequence, and rewires the edges by degree-preserving swaps to a target homophily $h\in[0.05,0.95]$, following the idea of \citet{zhu2020beyond}. We draw three rewirings and 20-per-class splits for each $h$. With $C$ classes the contraction per step is $\lambda_C=h-(1-h)/(C-1)$, so for $C{=}7$ every $h<0.5$ lies below the threshold.
\paragraph{The looped model on cSBM, per cell.} The cSBM grid covers $h\in[0.05,0.95]$ and $d\in\{5,10,20\}$. The depth the linear theory prefers changes at $\kappa_c$, from $0.4$ steps below to $4.2$ above, and the depth ICDS selects rises from $7.4$ to $13.1$ iterations across $\kappa_c$. The ICDS depth rises with $\kappa$ ($\rho{=}0.62$, $p<10^{-3}$), and so does the oracle depth, more noisily where the accuracy curve is flat ($\rho{=}0.37$, $p{=}0.045$). The model exploits strong heterophily as the bound allows ($99.8\%$ at $h{=}0.05$, $d{=}20$).

\paragraph{The looped model on syn-Cora.} The oracle depth follows $h$ almost perfectly ($\rho{=}1.00$) and the ICDS depth nearly so ($\rho{=}0.98$). ICDS raises accuracy from $60.2\%$ to $63.2\%$ (Wilcoxon $p<10^{-4}$), from $47.7\%$ to $53.3\%$ on the heterophilous half and only from $72.8\%$ to $73.1\%$ on the homophilous half, where twelve iterations are already about right.

\paragraph{Remarks.}
\begin{enumerate}[label=(\alph*),leftmargin=*,itemsep=1pt,topsep=2pt]
\item Beyond the mixing depth the rows of $\hat A^k$ equilibrate, the noise variance saturates at $\Theta(1/n)$ while the signal keeps contracting as $|\lambda|^k$, and $\mathrm{SNR}_k$ falls. This is oversmoothing, and it caps the useful depth even when $\kappa>\kappa_c$ (in Fig.~\ref{fig:prop1}a the homophilous $d{=}20$ graphs select fewer iterations at the largest $\kappa$ than just above the threshold).
\item For weak features ($\mu\to0$, the regime of \citealp{baranwal2021graph}) the threshold is $\kappa_c\to1$. For Fig.~\ref{fig:prop1} it is $\kappa_c=\sqrt{1+\mu^2(1-\lambda^2)}\in[1.0,1.23]$, and the dashed line is drawn at $1.23$. With self-loops the effective $\lambda_d=(d\lambda+1)/(d+1)$ is pulled toward $+1$, so heterophilous graphs cross the threshold slightly later than homophilous ones of the same $\kappa$ (the triangles in Fig.~\ref{fig:prop1}a).
\item For $h<\tfrac12$ the signal $\lambda^ky$ alternates in sign with $k$. The separability bound is unaffected, but a readout shared across graphs and depths, as in a PFN decoder, cannot exploit odd steps on heterophilous graphs, one reason the learned model gains less from propagation at $h<\tfrac12$ than the bound allows (Fig.~\ref{fig:prop1}a).
\item With $C$ balanced classes the expected adjacency has, besides $\mathbf 1$, a $(C{-}1)$-dimensional class-contrast eigenspace with eigenvalue $\lambda_C=h-(1-h)/(C-1)$ (the same-class rate minus the rate of any one other class), and the argument goes through with $\lambda$ replaced by $\lambda_C$ and the one-step graph-noise variance by $\big(h(1-h)+\ldots\big)/d=O(1/d)$, and the threshold becomes $|\lambda_C|\sqrt d>\kappa_c$. Since $|\lambda_C|\le1/(C-1)$ for $h\le2/C$, strong heterophily is nearly unexploitable by propagation when $C$ is large. On syn-Cora ($C{=}7$, $d\approx4$) every $h<0.5$ has $|\lambda_C|\sqrt d<0.84$, below the threshold, and $k^\ast=0$, while $h=0.95$ has $\lambda_C=0.94$ and $k^\ast=9$ (Fig.~\ref{fig:prop1}b).
\end{enumerate}

\section{\texorpdfstring{Details of \LNP{}}{Details of Looped NodePFN}}
\label{app:loop}
\paragraph{Training.} Training takes 30 epochs of 1024 steps with $T{=}12$, about 9 GPU-hours on one A6000. The looped model has one tenth rather than one twelfth of the parameters because the encoder and decoder are not looped. We use \NP{}'s prior and schedule, with deep supervision implemented by concatenating the $T$ per-iteration outputs along the batch dimension so that the standard PFN loss averages over iterations. \LoopA{} has 2.97M parameters and $T{=}12$, \LoopB{} 5.33M and $T{=}6$, and the 1L control 2.97M. The final training losses are 1.21, 1.13 and 1.61.

\paragraph{Training cost.} Table~\ref{tab:costtrain} summarizes model size and training cost. Every job ran on a single NVIDIA RTX A6000 (48\,GB) of a shared eight-GPU server, and training took 7 to 10 GPU-hours per model. Measured side by side on idle GPUs, a training epoch takes 885\,s for \LoopA{} and 883\,s for \NPL{}, since both are bound by sampling the prior, and \LoopA{} needs 26\% less GPU memory (1.08 against 1.46\,GB). With the prior batches cached, an epoch of either looped model is about 1\% shorter than one of \NPL{} (332\,s for \LoopA{} and 333\,s for \LoopB{} against 336\,s), measured over three rounds on three GPUs in which every model trains once on every GPU. The difference is small because a block applied twelve times costs as much computation as twelve layers, and the saving plausibly comes from updating ten times fewer parameters. The whole study used about 70 GPU-hours of wall-clock time, including development runs, which is an upper bound because other jobs shared the server.

\begin{table}[h]\centering\small\setlength{\tabcolsep}{4pt}
\caption{Model size and training cost on one A6000. Memory is peak GPU memory in training. An epoch is timed without prior sampling (the prior batches cached), as the mean over three rounds on three GPUs in which every model trains once on every GPU, and end to end with the models trained side by side.}
\label{tab:costtrain}
\begin{tabular}{lrrrrr}
\toprule
Model & Params & Checkpoint & Memory & Epoch, model only & Epoch, end to end \\
\midrule
\NPL{} & 29.0M & 116\,MB & 1.46\,GB & 336\,s & 883\,s \\
\LoopA{} & 2.97M & 12\,MB & 1.08\,GB & 332\,s & 885\,s \\
\LoopB{} & 5.33M & 21\,MB & 1.10\,GB & 333\,s & 883\,s \\
\bottomrule
\end{tabular}
\end{table}

\paragraph{Inference cost.} Table~\ref{tab:costsize} gives the inference cost by graph size and Table~\ref{tab:cost} for every graph, measured on an idle GPU. After ICDS the prediction is faster than \NPL{} on 21 of the 23 graphs, by 2.2 times on the median graph and 3.0 times over all 23 graphs, and the speedup grows with the graph, from 1.3 times under 1,000 nodes to 2.7 times over 10,000. A prediction costs as many block applications as the selected depth, so the speedup is set by $\hat T$ (Spearman $\rho{=}{-0.97}$ across the graphs), from 5.1 times on actor ($\hat T{=}2$) and about 3.5 times at $\hat T{=}3$ to parity at $\hat T{=}12$. On dblp, for example, ICDS takes 2.7\,s once and raises the accuracy of \LoopA{} from $64.0\%$ at the training depth to $71.8\%$, that of \NPL{}, and every later prediction is 3.4 times faster. Every iteration is trained to be decoded (\S\ref{sec:arch}), so a looped model can also stop before $\hat T$ when time is short, while \NPL{} can stop early only through a decoder trained for each layer, as in the early-exit readout of \S\ref{sec:lens}.

\paragraph{One-off cost of ICDS.} ICDS runs once per graph and takes 2.7\,s on the median graph, so a single prediction with ICDS takes 2.6\,s longer than one of \NPL{}. On small graphs this overhead is trivial, e.g., on texas ICDS and the prediction together take 0.05\,s against 0.01\,s for \NPL{}, and on the six graphs under 1,000 nodes the overhead is at most 0.23\,s. With five hold-outs instead of twenty, ICDS takes 0.7\,s on the median graph, and the mean accuracy is $66.0\%$ against $66.3\%$ for \LoopA{} and $66.9\%$ with either number of hold-outs for \LoopB{}.

\paragraph{Exceptions.} The prediction is slower than \NPL{} only on air-europe and air-brazil, where ICDS selects more iterations than the training depth. On graphs under 5,000 nodes the twenty hold-outs of ICDS run in one batch to save time, which is why Table~\ref{tab:cost} lists more GPU memory for the looped models on those graphs (at most 8.4\,GB, on squirrel, against 1.0\,GB for the prediction). Across the 23 graphs ICDS raises the mean accuracy from $64.6\%$ to $66.3\%$ on this split and lowers it on three graphs, most on air-usa (from $56.2\%$ to $53.7\%$).

\begin{table}[h]\centering\small\setlength{\tabcolsep}{4pt}
\caption{Inference cost by graph size on one idle A6000 (standard protocol, split~0), medians over the graphs of each group. A looped model predicts at the depth $\hat T$ selected by ICDS, with its median speedup over \NPL{} in parentheses, and ICDS runs once per graph with 20 / 5 hold-outs. Table~\ref{tab:cost} gives every graph.}
\label{tab:costsize}
\begin{tabular}{lrrrrr}
\toprule
 & \NPL{} & \multicolumn{2}{c}{\LoopA{}} & \multicolumn{2}{c}{\LoopB{}} \\
\cmidrule(lr){2-2}\cmidrule(lr){3-4}\cmidrule(lr){5-6}
Graphs & Pass (ms) & Pass (ms) & ICDS (s) & Pass (ms) & ICDS (s) \\
\midrule
$<$1,000 nodes (6) & 11 & 10 (1.3$\times$) & 0.05 / 0.02 & 10 (1.3$\times$) & 0.07 / 0.03 \\
1,000--10,000 (6) & 35 & 20 (2.4$\times$) & 0.66 / 0.17 & 20 (1.8$\times$) & 0.97 / 0.25 \\
$>$10,000 (11) & 186 & 83 (2.7$\times$) & 4.4 / 1.1 & 174 (1.9$\times$) & 6.6 / 1.7 \\
\midrule
All (23) & 106 & 31 (2.2$\times$) & 2.7 / 0.67 & 67 (1.8$\times$) & 4.0 / 1.0 \\
\bottomrule
\end{tabular}

\end{table}

\begin{table}[h]\centering\scriptsize\setlength{\tabcolsep}{3pt}
\caption{Inference cost per graph on one idle A6000 (standard protocol, split~0, preprocessing and checkpoint loading excluded). Pass is one prediction pass, for a looped model at the depth $\hat T$ selected by ICDS, which runs once per graph. ICDS scores the hold-outs of all graphs by accuracy here. Pass times are medians of nine rounds in which the three models alternate, GB is peak GPU memory, and bold marks the fastest pass.}
\label{tab:cost}
\IfFileExists{figs/table_cost.tex}{\begin{tabular}{lrrrrrrrrrrrr}
\toprule
 & & & \multicolumn{2}{c}{\NPL{}, 29.0M} & \multicolumn{4}{c}{\LoopA{}, 2.97M} & \multicolumn{4}{c}{\LoopB{}, 5.33M} \\
\cmidrule(lr){4-5}\cmidrule(lr){6-9}\cmidrule(lr){10-13}
Dataset & Nodes & Context & Pass (ms) & GB & ICDS (s) & $\hat T$ & Pass (ms) & GB & ICDS (s) & $\hat T$ & Pass (ms) & GB \\
\midrule
\multicolumn{13}{l}{\textit{Homophilous}} \\
cora & 2,708 & 140 & 21.8 & 0.7 & 0.38 & 8 & 15.5 & 2.1 & 0.56 & 1 & \textbf{5.9} & 2.1 \\
citeseer & 3,327 & 120 & 24.2 & 0.8 & 0.44 & 3 & \textbf{8.4} & 2.3 & 0.65 & 3 & 13.8 & 2.3 \\
pubmed & 19,717 & 60 & 111 & 1.0 & 2.8 & 3 & \textbf{31.5} & 1.0 & 4.2 & 2 & 42.2 & 1.0 \\
air-usa & 1,190 & 80 & 17.8 & 1.0 & 0.28 & 4 & \textbf{8.5} & 3.3 & 0.42 & 4 & 13.3 & 3.3 \\
air-europe & 399 & 80 & 12.6 & 0.8 & 0.12 & 15 & 14.8 & 1.8 & 0.18 & 4 & \textbf{9.2} & 1.8 \\
air-brazil & 131 & 80 & \textbf{11.4} & 0.9 & 0.05 & 16 & 14.3 & 1.1 & 0.06 & 12 & 23.0 & 1.1 \\
wikics & 11,701 & 580 & 169 & 2.1 & 4.2 & 4 & \textbf{62.4} & 2.1 & 6.3 & 6 & 172 & 2.1 \\
amazon-computer & 13,752 & 200 & 186 & 2.3 & 4.7 & 5 & \textbf{83.3} & 2.3 & 7.0 & 3 & 98.7 & 2.3 \\
amazon-photo & 7,650 & 160 & 97.4 & 1.6 & 2.4 & 4 & \textbf{37.0} & 1.6 & 3.6 & 5 & 84.1 & 1.6 \\
dblp & 17,716 & 80 & 106 & 1.2 & 2.7 & 3 & \textbf{30.9} & 1.2 & 4.0 & 7 & 125 & 1.2 \\
coauthor-cs & 18,333 & 300 & 135 & 1.4 & 3.3 & 6 & \textbf{70.5} & 1.4 & 5.0 & 3 & 71.5 & 1.4 \\
coauthor-physics & 34,493 & 100 & 274 & 2.6 & 7.0 & 7 & \textbf{165} & 2.6 & 10.5 & 5 & 230 & 2.6 \\
deezer & 28,281 & 40 & 170 & 1.3 & 4.3 & 4 & \textbf{62.4} & 1.3 & 6.4 & 12 & 331 & 1.3 \\
\midrule
\multicolumn{13}{l}{\textit{Heterophilous}} \\
cornell & 183 & 87 & 10.2 & 1.0 & 0.05 & 4 & \textbf{3.7} & 1.1 & 0.06 & 3 & 5.3 & 1.1 \\
texas & 183 & 87 & 10.0 & 0.9 & 0.05 & 6 & 5.2 & 0.9 & 0.06 & 2 & \textbf{3.6} & 0.9 \\
wisconsin & 251 & 120 & 10.6 & 0.9 & 0.06 & 12 & \textbf{10.5} & 1.0 & 0.08 & 6 & 10.5 & 1.0 \\
chameleon & 890 & 409 & 16.5 & 0.9 & 0.23 & 6 & \textbf{9.9} & 2.5 & 0.34 & 4 & 12.4 & 2.5 \\
actor & 7,600 & 3,648 & 125 & 1.1 & 2.9 & 2 & \textbf{24.4} & 1.1 & 4.2 & 3 & 66.8 & 1.1 \\
minesweeper & 10,000 & 5,000 & 191 & 1.3 & 4.4 & 12 & \textbf{191} & 1.3 & 6.6 & 7 & 222 & 1.3 \\
tolokers & 11,758 & 5,879 & 480 & 4.3 & 11.1 & 5 & 213 & 4.3 & 16.7 & 2 & \textbf{174} & 4.3 \\
amazon-ratings & 24,492 & 12,246 & 1010 & 4.9 & 21.4 & 4 & 342 & 4.9 & 32.1 & 2 & \textbf{342} & 4.9 \\
questions & 48,921 & 24,460 & 4100 & 18.5 & 87.0 & 3 & 1039 & 18.5 & 130.6 & 1 & \textbf{697} & 18.5 \\
squirrel & 2,223 & 1,053 & 46.0 & 1.0 & 0.88 & 8 & 31.4 & 8.4 & 1.3 & 3 & \textbf{25.3} & 8.4 \\
\midrule
All 23 graphs, total / max & & & 7.3\,s & 18.5 & 161 & & 2.5\,s & 18.5 & 241 & & 2.8\,s & 18.5 \\
\bottomrule
\end{tabular}
}{\todo{table\_cost.tex}}
\end{table}

\paragraph{ICDS design and sensitivity.} ICDS uses the hold-out fraction $q{=}0.2$, accuracy scoring and 20 hold-outs, breaks ties toward the smaller $T$, and costs $20\,T_{\max}$ block applications once per graph. It keeps the query nodes in the sequence, where they are valid in-context input with features and edges but no labels. Removing them leaves, e.g., 140 of Cora's 2708 nodes in a nearly edgeless graph on which propagation depth is invisible, so the depth of this variant does not increase with $h$ ($\rho$ between $-0.52$ and $0.11$), and without smoothing it falls below the training depth (Table~\ref{tab:depthrules}). Table~\ref{tab:icds_sens} varies $q$ and the number of hold-outs on all 23 graphs (\LoopA{}, split~0). Every setting improves on the training depth. The setting used in this paper, $q{=}0.2$ with 20 hold-outs, is the best under the standard protocol and within $0.4\%$ of the best without smoothing, and with five hold-outs instead of twenty ICDS reaches $66.0\%$ against $66.3\%$ under the standard protocol and $64.1\%$ against $64.3\%$ without smoothing.

\begin{table}[h]\centering\small
\caption{ICDS sensitivity (\LoopA{}, 23 graphs, split~0). Accuracy in \%, gain over the training depth $T{=}12$, number of graphs where ICDS is ahead, Wilcoxon $p$, and the share of the oracle's gain over the training depth that ICDS recovers.}
\label{tab:icds_sens}
\begin{tabular}{llcccccc}
\toprule
Condition & $q$ / hold-outs & fixed & ICDS & $\Delta$ & wins & $p$ & oracle gain recovered \\
\midrule
\multirow{5}{*}{standard} & 0.1 / 20 & 64.6 & 65.8 & $+1.2$ & 14 & 0.024 & 39\% \\
 & 0.2 / 5 & 64.6 & 66.0 & $+1.4$ & 16 & 0.021 & 44\% \\
 & \textbf{0.2 / 20} & 64.6 & \textbf{66.3} & $+1.8$ & 17 & 0.002 & 55\% \\
 & 0.2 / 50 & 64.6 & 66.3 & $+1.7$ & 16 & 0.006 & 53\% \\
 & 0.3 / 20 & 64.6 & 66.0 & $+1.4$ & 13 & 0.035 & 44\% \\
\midrule
\multirow{5}{*}{no smoothing} & 0.1 / 20 & 63.6 & \textbf{64.7} & $+1.2$ & 16 & 0.007 & 39\% \\
 & 0.2 / 5 & 63.4 & 64.1 & $+0.7$ & 12 & 0.29 & 23\% \\
 & \textbf{0.2 / 20} & 63.4 & 64.3 & $+1.0$ & 12 & 0.062 & 33\% \\
 & 0.2 / 50 & 63.4 & 64.6 & $+1.3$ & 14 & 0.015 & 46\% \\
 & 0.3 / 20 & 63.5 & 64.6 & $+1.1$ & 11 & 0.085 & 38\% \\
\bottomrule
\end{tabular}
\end{table}

\paragraph{When ICDS fails: label-sparse graphs.} With harder features ($\mu{=}0.5$) and only $5\%$ of the nodes labeled ($51$ nodes, hence $10$ pseudo-queries per hold-out, on $120$ cSBM graphs), ICDS selects $\hat T{=}1$ on $37$ of $120$ graphs and reaches $62.1\%$ against $63.7\%$ at the training depth (Wilcoxon $p{<}10^{-4}$), while the oracle reaches $65.2\%$. The cause is the held-out curve, which overestimates the first iteration's accuracy by $7\%$. With ten held-out nodes the curve is too coarse to locate an optimum, so with features this weak ICDS needs more than roughly fifty labeled nodes.

\paragraph{Depth rules.} Table~\ref{tab:depthrules} compares seven ways of choosing the depth for both looped models on split~0. They are the training depth, the best single global $T$ for all graphs chosen with test labels (one integer, so a weak oracle), ICDS, ICDS on the context-only graph (\S\ref{sec:icds}), ICDS choosing the branch schedule of \S\ref{sec:exp} together with $T$, the per-graph oracle, and the oracle over $(T,g)$. A single global $T$ chosen with test labels reaches $65.9\%$ and $66.4\%$ under the standard protocol, against $66.3\%$ and $66.9\%$ with ICDS, and $64.7\%$ and $64.3\%$ without smoothing, against $64.3\%$ and $64.4\%$. Therefore, most of the gain over the training depth comes from not using depth 12, and ICDS comes within $0.4\%$ of the best global $T$ or above it without test labels. The best depth per graph exceeds the best global depth by $1.8\%$ and $2.1\%$ under the standard protocol and by $1.7\%$ and $1.8\%$ without smoothing, so no single depth suffices. The best global $T$ of \LoopA{} is $7$ rather than $12$. Only the per-graph rules follow homophily, and only when the query nodes stay in the sequence. Under the standard protocol, where the depth does not follow $h$, the ICDS depth still follows the per-graph oracle depth ($\rho{=}0.38$ for \LoopA{} and $0.36$ for \LoopB{} over the 57 informative graph--split pairs, $p{\le}0.006$).

\begin{table}[h]\centering\small
\caption{Depth rules (split~0, single pass, both protocols). Mean accuracy over the 23 graphs in \% (in parentheses, the difference to \NPL{}'s $67.6$ standard / $65.8$ no smoothing). The last two columns give $\rho(\hat T,h)$ for \LoopA{} and \LoopB{}. With schedule: message passing in the first $g$ iterations only, $(T,g)$ chosen together (\S\ref{sec:exp}). Gray rows select with test labels (the best global $T$ and the oracles) and are not methods.}
\label{tab:depthrules}
\IfFileExists{figs/table2_depth.tex}{\resizebox{\textwidth}{!}{\begin{tabular}{llcccc}
\toprule
Condition & Rule & \LoopA{}$\times$12 & \LoopB{}$\times$6 & $\rho(\hat T,h)$ 1L & $\rho(\hat T,h)$ 2L \\
\midrule
\multirow{7}{*}{Standard (\NP{} $k$)} & fixed, trained $T$ (12 / 6) & 64.6 (-3.0) & 65.6 (-2.0) & -- & -- \\
 & \textcolor{gray}{fixed, best global $T$ (7 / 3)} & \textcolor{gray}{65.9 (-1.6)} & \textcolor{gray}{66.4 (-1.2)} & -- & -- \\
 & ICDS & 66.3 (-1.3) & 66.9 (-0.7) & -0.17 & +0.17 \\
 & ICDS, ctx-only graph & 65.5 (-2.1) & 66.3 (-1.3) & +0.11 & -0.52 \\
 & ICDS, with schedule & 66.1 (-1.5) & 67.3 (-0.3) & -0.20 & -0.32 \\
 & \textcolor{gray}{oracle} & \textcolor{gray}{67.7 (+0.2)} & \textcolor{gray}{68.5 (+0.9)} & \textcolor{gray}{-0.09} & \textcolor{gray}{+0.00} \\
 & \textcolor{gray}{oracle, with schedule} & \textcolor{gray}{69.1 (+1.5)} & \textcolor{gray}{69.3 (+1.7)} & \textcolor{gray}{-0.59} & \textcolor{gray}{-0.12} \\
\midrule
\multirow{7}{*}{No smoothing ($k{=}0$)} & fixed, trained $T$ (12 / 6) & 63.4 (-2.4) & 64.1 (-1.7) & -- & -- \\
 & \textcolor{gray}{fixed, best global $T$ (7 / 8)} & \textcolor{gray}{64.7 (-1.1)} & \textcolor{gray}{64.3 (-1.6)} & -- & -- \\
 & ICDS & 64.3 (-1.5) & 64.4 (-1.4) & +0.43 & +0.63 \\
 & ICDS, ctx-only graph & 63.2 (-2.6) & 61.7 (-4.1) & -0.05 & -0.04 \\
 & ICDS, with schedule & 64.9 (-0.9) & 64.8 (-1.0) & +0.48 & +0.47 \\
 & \textcolor{gray}{oracle} & \textcolor{gray}{66.4 (+0.6)} & \textcolor{gray}{66.1 (+0.3)} & \textcolor{gray}{+0.72} & \textcolor{gray}{+0.47} \\
 & \textcolor{gray}{oracle, with schedule} & \textcolor{gray}{67.3 (+1.5)} & \textcolor{gray}{66.9 (+1.1)} & \textcolor{gray}{+0.33} & \textcolor{gray}{+0.32} \\
\bottomrule
\end{tabular}}}{\todo{table2\_depth.tex}}
\end{table}

\paragraph{Per-node depth.} ICDS picks one depth per graph. From the per-node prediction trajectories (23 graphs, both conditions, both looped models) we evaluated three label-free per-node rules. A node stops once its predicted class has been stable for $s\in\{2,3\}$ consecutive iterations, or at its most confident iteration up to $\hat T$. None reaches the per-graph choice. The best ($s{=}3$) is $0.3$--$1.6\%$ below ICDS and $s{=}2$ is $1.3$--$6.3\%$ below. A better per-node rule could still help, since a per-node oracle, which credits a node when any iteration predicts it correctly, reaches $80$--$82\%$, $13$--$18\%$ above ICDS, but a node's own trajectory does not reveal when it is right. Exploiting it would need a learned router, as in mixture-of-recursions models~\citep{bae2025mor}.

\paragraph{Branch schedule.} Table~\ref{tab:gate} gives the numbers behind the last paragraph of \S\ref{sec:exp}. It reports accuracy as all, homophilous and heterophilous means over the 23 graphs (mean $\pm$ std over three splits) when the message-passing branch is kept for the first $g\in\{1,2,3,\text{all}\}$ iterations and zeroed in later iterations, with $(T,g)$ chosen by ICDS or by an oracle. On the four majority-level graphs, ROC-AUC scoring also considers $g{=}0$. The oracle prefers a finite $g$ on 8--17 of the 23 graphs, ICDS on 5--12.

\begin{table}[h]\centering\small
\caption{In-context branch schedule, mean $\pm$ std over three splits, single pass, both protocols. Accuracy (\%) over all 23 graphs, the 13 homophilous and the 10 heterophilous ones, when message passing is kept for the first $g$ iterations only, with $(T,g)$ chosen by ICDS or by an oracle, and \NPL{} for reference. Without smoothing, the results on air-europe vary between runs, so the ICDS means differ from Table~\ref{tab:main_submitted} by up to $0.6\%$.}
\label{tab:gate}
\setlength{\tabcolsep}{4pt}\IfFileExists{figs/table3_gate.tex}{\begin{tabular}{lllccccc}
\toprule
Condition & Model & Graphs & \NPL{} & ICDS & ICDS+sched. & Oracle $T$ & Oracle $T$+sched. \\
\midrule
\multirow{6}{*}{Standard} & \multirow{3}{*}{\LoopA{}} & all & 66.6$\pm$0.7 & 66.3$\pm$0.3 & 66.2$\pm$0.1 & 67.8$\pm$0.2 & 69.0$\pm$0.0 \\
 &  & homo. & 68.5$\pm$1.0 & 69.3$\pm$0.3 & 68.5$\pm$0.8 & 70.6$\pm$0.5 & 71.6$\pm$0.5 \\
 &  & hetero. & 64.2$\pm$0.4 & 62.3$\pm$0.7 & 63.3$\pm$0.9 & 64.1$\pm$0.3 & 65.7$\pm$0.6 \\
\cmidrule(lr){2-8}
 & \multirow{3}{*}{\LoopB{}} & all & 66.6$\pm$0.7 & 66.5$\pm$0.3 & 67.0$\pm$0.2 & 68.3$\pm$0.2 & 69.4$\pm$0.2 \\
 &  & homo. & 68.5$\pm$1.0 & 70.1$\pm$0.7 & 70.2$\pm$0.7 & 72.0$\pm$0.6 & 72.6$\pm$0.5 \\
 &  & hetero. & 64.2$\pm$0.4 & 61.8$\pm$0.4 & 63.0$\pm$0.7 & 63.5$\pm$0.2 & 65.2$\pm$0.7 \\
\midrule
\multirow{6}{*}{No smoothing} & \multirow{3}{*}{\LoopA{}} & all & 65.0$\pm$0.6 & 64.5$\pm$0.5 & 64.9$\pm$0.4 & 66.3$\pm$0.3 & 67.2$\pm$0.5 \\
 &  & homo. & 66.0$\pm$0.7 & 66.3$\pm$0.3 & 66.4$\pm$0.2 & 68.0$\pm$0.3 & 68.4$\pm$0.3 \\
 &  & hetero. & 63.7$\pm$0.5 & 62.1$\pm$0.9 & 63.1$\pm$1.0 & 64.0$\pm$0.3 & 65.5$\pm$0.8 \\
\cmidrule(lr){2-8}
 & \multirow{3}{*}{\LoopB{}} & all & 65.0$\pm$0.6 & 64.6$\pm$0.4 & 65.3$\pm$0.4 & 66.2$\pm$0.0 & 67.3$\pm$0.3 \\
 &  & homo. & 66.0$\pm$0.7 & 67.0$\pm$0.3 & 67.1$\pm$0.2 & 68.5$\pm$0.1 & 69.0$\pm$0.1 \\
 &  & hetero. & 63.7$\pm$0.5 & 61.6$\pm$0.5 & 62.8$\pm$0.8 & 63.3$\pm$0.2 & 65.0$\pm$0.7 \\
\bottomrule
\end{tabular}}{\todo{table3\_gate.tex}}
\end{table}

\begin{figure}[h]
\centering
\subfigc{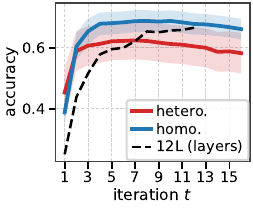}{0.315\textwidth}{\LoopA{}, standard}\hfill\subfigc{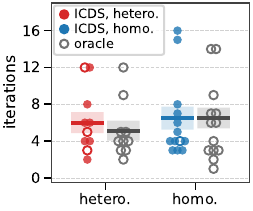}{0.315\textwidth}{chosen depth}\hfill\subfigc{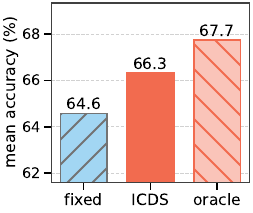}{0.315\textwidth}{accuracy by rule}\\[2pt]
\subfigc{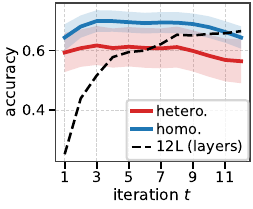}{0.315\textwidth}{\LoopB{}, standard}\hfill\subfigc{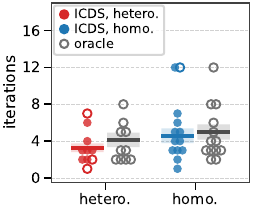}{0.315\textwidth}{chosen depth}\hfill\subfigc{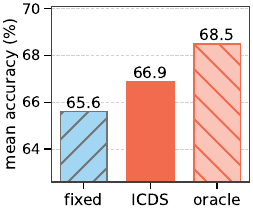}{0.315\textwidth}{accuracy by rule}\\[2pt]
\subfigc{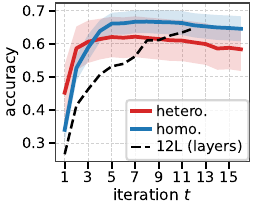}{0.315\textwidth}{\LoopA{}, no smoothing}\hfill\subfigc{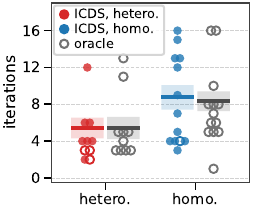}{0.315\textwidth}{chosen depth}\hfill\subfigc{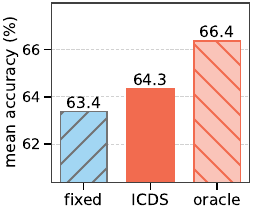}{0.315\textwidth}{accuracy by rule}\\[2pt]
\subfigc{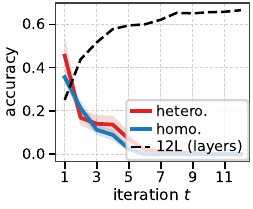}{0.315\textwidth}{\NPone{} looped, standard}
\caption{\LNP{}, other models and conditions. Accuracy per iteration and chosen depth as in Fig.~\ref{fig:loop}a,\,b, and mean accuracy by rule for \LoopA{} under the standard protocol (a--c), \LoopB{} under the standard protocol (d--f) and \LoopA{} without smoothing (g--i). The chosen depth is unrelated to $h$ under the standard protocol and rises with it without smoothing ($\rho{=}-0.17$, $0.17$ and $0.43$, $p{=}0.48$, $0.48$ and $0.067$). (j) \NPone{}, trained without looping, applied repeatedly at inference (split~0): accuracy falls below 1\% by $t{=}6$ in both groups.}
\label{fig:loop_app}
\end{figure}

\paragraph{Other models and conditions.} The accuracy of \LoopA{} under the standard protocol peaks at $65.9\%$ at $t{=}7$, before the training depth, and declines slowly to $62.7\%$ at $t{=}16$ (Fig.~\ref{fig:loop_app}a). Figure~\ref{fig:loop_app} repeats Fig.~\ref{fig:loop} for \LoopA{} and \LoopB{} under the standard protocol and for \LoopA{} without smoothing (\LoopB{} without smoothing is Fig.~\ref{fig:loop}b). Without smoothing the chosen depth rises with $h$. On split~0 this falls short of significance for \LoopA{} ($\rho{=}0.43$, $p{=}0.067$), and pooled over graph--split pairs it is significant for both models. For \LoopB{} the oracle depth rises with $h$ ($\rho{=}0.42$, $p\le10^{-3}$), from $4.0$ iterations on heterophilous to $6.5$ on homophilous graphs, and the ICDS depth follows it ($\rho{=}0.31$, $p{=}0.017$, from $4.6$ to $6.6$). For \LoopA{} the oracle depth rises from $6.4$ iterations on heterophilous to $8.8$ on homophilous graphs ($\rho{=}0.46$, $p\le10^{-3}$) and the ICDS depth from $6.4$ to $8.8$ ($\rho{=}0.36$, $p{=}0.007$).

\begin{figure}[h]
\centering
\subfigc{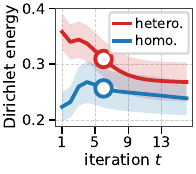}{0.243\textwidth}{\LoopA{}, standard}\hfill\subfigc{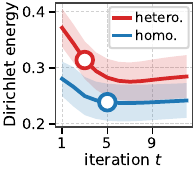}{0.243\textwidth}{\LoopB{}, standard}\hfill\subfigc{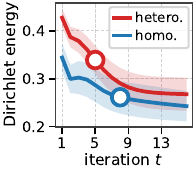}{0.243\textwidth}{\LoopA{}, no smoothing}\hfill\subfigc{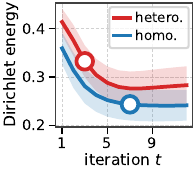}{0.243\textwidth}{\LoopB{}, no smoothing}
\caption{\textbf{Every iteration smooths.} Dirichlet energy of the query representations after each iteration, group mean $\pm$ s.e., for both looped models under both conditions. The open circle marks the mean depth ICDS selects for each group. Unlike \NPL{}, whose energy rebounds after layer~2 (Fig.~\ref{fig:sepgap}b), the looped block lowers it at every iteration.}
\label{fig:loop_energy}
\end{figure}

\paragraph{Every iteration smooths.} Figure~\ref{fig:loop_energy} gives the Dirichlet energy per iteration for all four model--condition pairs, the per-iteration counterpart of the per-layer energy of \S\ref{sec:rep} (Fig.~\ref{fig:sepgap}b). In \NPL{} the energy drops in layers~1--2 and then rises again (without smoothing, heterophilous group mean $0.68\to0.32\to0.42$ by layer~5), because its later layers propagate little and their attention and feed-forward blocks re-sharpen the representation. In the looped models it falls at every iteration ($0.43\to0.27$ for \LoopA{}) and never recovers, because the shared block propagates each time. This is consistent with the decline past the optimum and the lower accuracy on heterophilous graphs, where ICDS stops earlier than on homophilous graphs while the energy is still falling.

\begin{figure}[h]
\centering
\subfigc{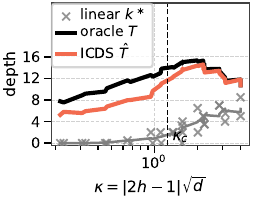}{0.315\textwidth}{\LoopA{}, cSBM: depth vs.\ $\kappa$}\hfill\subfigc{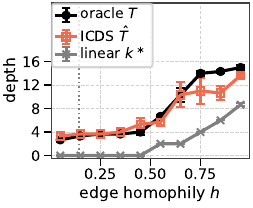}{0.315\textwidth}{\LoopA{}, syn-Cora: depth vs.\ $h$}\hfill\subfigc{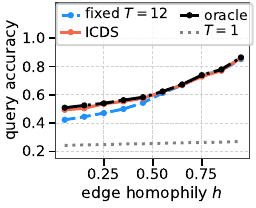}{0.315\textwidth}{\LoopA{}, syn-Cora: accuracy}\\[2pt]
\subfigc{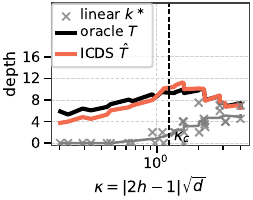}{0.315\textwidth}{\LoopB{}, cSBM: depth vs.\ $\kappa$}\hfill\subfigc{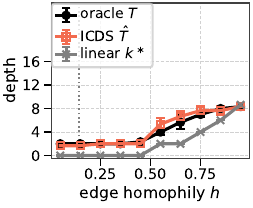}{0.315\textwidth}{\LoopB{}, syn-Cora: depth vs.\ $h$}\hfill\subfigc{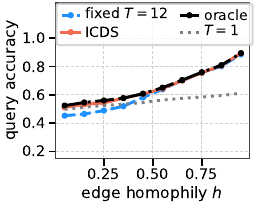}{0.315\textwidth}{\LoopB{}, syn-Cora: accuracy}
\caption{Proposition~\ref{prop:snr} on the looped models, \LoopA{} (a--c) and \LoopB{} (d--f, $T_{\max}{=}12$, one iteration is two propagation steps). Depth panels: linear depth $k^\ast$ ($\times$), oracle and ICDS iterations. Accuracy panels: after one iteration, at the training depth, with ICDS and with the oracle.}
\label{fig:prop1}\label{fig:prop1_loop2l}
\end{figure}

\paragraph{cSBM and syn-Cora with \LoopB{}.} Figure~\ref{fig:prop1} (d--f) repeats the cSBM and syn-Cora experiments of Fig.~\ref{fig:loop}c,\,d with \LoopB{}$\times$6 ($T_{\max}{=}12$, one iteration is two propagation steps). On syn-Cora \LoopB{} behaves like \LoopA{}. The oracle and ICDS depth are about $2$ for every $h<0.5$ and rise to $7$ at $h{=}0.95$ ($\rho{=}0.97$ and $0.98$ with $h$), and ICDS raises accuracy from $62.9\%$ to $65.7\%$ (from $50.1\%$ to $55.4\%$ on the heterophilous half, $23$ of $30$ graphs, $p{<}10^{-4}$). On the two-class cSBM the block's two hops per iteration make the depth--$\kappa$ relation flatter (Fig.~\ref{fig:prop1}d).

\section{Depth selection in practice}
\label{app:selection}
This section reports how the settings of ICDS affect its accuracy and cost, and how ICDS performs with few labeled nodes. Unless stated otherwise, a mean score is over the 23 benchmarks as in Table~\ref{tab:main}, with accuracy on 19 graphs and ROC-AUC on the four majority-level graphs, for a single pass under the standard protocol and over three splits. The default ICDS is the one in Table~\ref{tab:main}. It selects only the depth, with 20 hold-outs and $T_{\max}{=}16$ for \LoopA{} and $12$ for \LoopB{}, and scores the hold-outs by accuracy on the 19 graphs and by ROC-AUC on the other four. ICDS has two forms, one that selects the depth and one that also selects the branch schedule. Table~\ref{tab:icds_settings} lists both, together with the settings that change only the hold-outs, their scoring or the maximum depth $T_{\max}$.

\begin{table}[h]\centering\small
\caption{ICDS and its settings in this section. Mean score (\%) over the 23 benchmarks and three splits, single pass, standard protocol. The two forms of ICDS are in bold, and each other row changes the default ICDS as stated.}
\label{tab:icds_settings}
\setlength{\tabcolsep}{4pt}
\begin{tabular}{lp{0.37\textwidth}ccl}
\toprule
Selection & What changes & \LoopA{} & \LoopB{} & Section \\
\midrule
\textbf{ICDS (default)} & -- & 64.0 & 64.6 & \S\ref{sec:icds} \\
\textbf{ICDS with the branch schedule} & also selects $g$ & 64.8 & 65.6 & \S\ref{sec:exp}, \ref{app:hetero} \\
Accuracy scoring & accuracy on all 23 graphs when selecting & 63.7 & 64.0 & \ref{app:questions} \\
Fewer hold-outs & $n{=}10$, $T_{\max}{=}8$ & 63.8 & 64.3 & \ref{app:cost} \\
Size-dependent hold-outs & $n$ from the number of labeled nodes, $T_{\max}{=}8$ if $n{<}20$ & 64.0 & 64.5 & \ref{app:cost} \\
\bottomrule
\end{tabular}
\end{table}

\subsection{ROC-AUC scoring on the majority-level graphs}
\label{app:questions}
Following \NP{}, deezer, minesweeper, tolokers and questions are reported in ROC-AUC. On these graphs every depth predicts the majority class, so held-out accuracy is flat (0.970 at every depth on questions) and cannot guide the choice of depth. In Table~\ref{tab:main}, ICDS scores the hold-outs of these four graphs by ROC-AUC, and the mean score averages their ROC-AUC with the accuracy of the other 19 graphs, as \NP{} does. Table~\ref{tab:main_split} reports the two metrics separately, Table~\ref{tab:main_submitted} uses accuracy on all 23 graphs, as do Tables~\ref{tab:icds_sens}, \ref{tab:depthrules} and \ref{tab:gate} in Appendix~\ref{app:loop}, and Table~\ref{tab:icds_auc} compares the two scorings on each majority-level graph.

With the branch schedule, ROC-AUC scoring gives both looped models a higher mean ROC-AUC than \NPL{}, with higher values on three of the four graphs and lower values on deezer. The largest change is on questions, where accuracy-scored ICDS ranks the test nodes below chance. Positive nodes there have a much higher degree than negative ones (18.9 against 5.9), and the edges carry little label information, so each iteration moves a positive node toward its mostly negative neighbors. ROC-AUC scoring selects $g{=}0$ for \LoopA{} on all three splits, which switches message passing off and raises its ROC-AUC from 0.44 to 0.66.

\begin{table}[h]\centering\small
\caption{Table~\ref{tab:main} with one metric per row. Accuracy (\%) over the 19 informative graphs and their homophilous and heterophilous groups, and ROC-AUC ($\times100$) over the four majority-level graphs, where ICDS scores the hold-outs by ROC-AUC. Mean $\pm$ std over three splits.}
\label{tab:main_split}
\renewcommand{\arraystretch}{1.15}\resizebox{\textwidth}{!}{\begin{tabular}{lccccccccc}
\toprule
 & \multicolumn{2}{c}{\NP{}} & \multicolumn{2}{c}{\LoopA{}$\times$12} & \multicolumn{2}{c}{\LoopB{}$\times$6} & \LoopA{} & \multicolumn{2}{c}{\LoopA{} + schedule} \\
\cmidrule(lr){2-3}\cmidrule(lr){4-5}\cmidrule(lr){6-7}\cmidrule(lr){8-8}\cmidrule(lr){9-10}
Graphs & 12L & 1L & fixed $T$ & ICDS & fixed $T$ & ICDS & oracle $T$ & ICDS & oracle \\
Params (M) & 29.0 & 2.97 & 2.97 & 2.97 & 5.33 & 5.33 & 2.97 & 2.97 & 2.97 \\
\midrule
\multicolumn{10}{l}{\textit{Standard (\NP{} $k$)}} \\
Informative (19), accuracy & \textbf{64.4$\pm$1.0} & 34.5$\pm$1.8 & 62.0$\pm$0.2 & \underline{64.1$\pm$0.3} & 63.2$\pm$0.3 & \textbf{64.4$\pm$0.4} & \textcolor{gray}{65.8$\pm$0.2} & 64.0$\pm$0.2 & \textcolor{gray}{67.0$\pm$0.1} \\
\quad homophilous (12) & 69.8$\pm$1.2 & 35.8$\pm$1.1 & 68.9$\pm$0.5 & \underline{71.1$\pm$0.3} & 70.7$\pm$0.2 & \textbf{72.0$\pm$0.8} & \textcolor{gray}{72.2$\pm$0.5} & 70.3$\pm$0.9 & \textcolor{gray}{72.9$\pm$0.6} \\
\quad heterophilous (7) & \textbf{55.1$\pm$0.6} & 32.3$\pm$3.1 & 50.1$\pm$0.3 & 52.0$\pm$1.0 & 50.1$\pm$0.5 & 51.5$\pm$0.6 & \textcolor{gray}{54.6$\pm$0.3} & \underline{53.4$\pm$1.2} & \textcolor{gray}{56.7$\pm$0.9} \\
Majority-level (4), ROC-AUC & \underline{65.6$\pm$0.8} & 60.2$\pm$0.7 & 60.9$\pm$0.6 & 63.5$\pm$0.2 & 62.5$\pm$0.7 & 65.4$\pm$0.6 & \textcolor{gray}{63.8$\pm$0.4} & \textbf{68.4$\pm$0.8} & \textcolor{gray}{69.3$\pm$0.5} \\
\midrule
\multicolumn{10}{l}{\textit{No smoothing ($k{=}0$)}} \\
Informative (19), accuracy & 62.5$\pm$0.8 & 32.0$\pm$1.3 & 60.8$\pm$0.1 & 62.0$\pm$0.5 & 62.1$\pm$0.7 & \textbf{62.7$\pm$0.5} & \textcolor{gray}{64.2$\pm$0.3} & \underline{62.6$\pm$0.5} & \textcolor{gray}{64.9$\pm$0.6} \\
\quad homophilous (12) & 67.1$\pm$0.9 & 31.9$\pm$0.4 & 67.0$\pm$0.2 & 67.8$\pm$0.0 & \underline{69.2$\pm$0.8} & \textbf{69.3$\pm$0.6} & \textcolor{gray}{69.6$\pm$0.4} & 68.0$\pm$0.2 & \textcolor{gray}{69.5$\pm$0.4} \\
\quad heterophilous (7) & \textbf{54.6$\pm$0.7} & 32.2$\pm$3.2 & 50.2$\pm$0.2 & 52.1$\pm$1.2 & 50.0$\pm$0.7 & 51.5$\pm$0.7 & \textcolor{gray}{54.8$\pm$0.5} & \underline{53.4$\pm$1.5} & \textcolor{gray}{56.9$\pm$1.1} \\
Majority-level (4), ROC-AUC & 59.6$\pm$1.2 & 55.4$\pm$0.7 & 57.4$\pm$1.1 & 60.0$\pm$1.1 & 58.5$\pm$0.9 & \underline{62.7$\pm$0.8} & \textcolor{gray}{60.5$\pm$1.0} & \textbf{63.4$\pm$0.4} & \textcolor{gray}{64.3$\pm$0.5} \\
\bottomrule
\end{tabular}}
\end{table}
\begin{table}[h]\centering\small
\caption{Accuracy (\%) over all 23 graphs. Unlike in Table~\ref{tab:main}, the four majority-level graphs are also reported in accuracy, and ICDS scores their hold-outs by accuracy. The results on the other 19 graphs are those of Table~\ref{tab:main}. Mean $\pm$ std over three splits, both protocols.}
\label{tab:main_submitted}
\renewcommand{\arraystretch}{1.15}\resizebox{\textwidth}{!}{\begin{tabular}{lccccccccc}
\toprule
 & \multicolumn{2}{c}{\NP{}} & \multicolumn{2}{c}{\LoopA{}$\times$12} & \multicolumn{2}{c}{\LoopB{}$\times$6} & \LoopA{} & \multicolumn{2}{c}{\LoopA{} + schedule} \\
\cmidrule(lr){2-3}\cmidrule(lr){4-5}\cmidrule(lr){6-7}\cmidrule(lr){8-8}\cmidrule(lr){9-10}
Graphs & 12L & 1L & fixed $T$ & ICDS & fixed $T$ & ICDS & oracle $T$ & ICDS & oracle \\
Params (M) & 29.0 & 2.97 & 2.97 & 2.97 & 5.33 & 5.33 & 2.97 & 2.97 & 2.97 \\
\midrule
\multicolumn{10}{l}{\textit{Standard (\NP{} $k$)}} \\
All (23) & \textbf{66.6$\pm$0.7} & 41.5$\pm$1.5 & 64.5$\pm$0.2 & 66.3$\pm$0.3 & 65.5$\pm$0.2 & \underline{66.5$\pm$0.3} & \textcolor{gray}{67.8$\pm$0.2} & 66.2$\pm$0.1 & \textcolor{gray}{69.0$\pm$0.0} \\
Homophilous (13) & 68.5$\pm$1.0 & 36.8$\pm$1.0 & 67.4$\pm$0.4 & \underline{69.3$\pm$0.3} & 69.2$\pm$0.1 & \textbf{70.1$\pm$0.7} & \textcolor{gray}{70.6$\pm$0.5} & 68.5$\pm$0.8 & \textcolor{gray}{71.6$\pm$0.5} \\
Heterophilous (10) & \textbf{64.2$\pm$0.4} & 47.7$\pm$2.1 & 60.7$\pm$0.2 & 62.3$\pm$0.7 & 60.8$\pm$0.4 & 61.8$\pm$0.4 & \textcolor{gray}{64.1$\pm$0.3} & \underline{63.3$\pm$0.9} & \textcolor{gray}{65.7$\pm$0.6} \\
\midrule
\multicolumn{10}{l}{\textit{No smoothing ($k{=}0$)}} \\
All (23) & \textbf{65.0$\pm$0.6} & 39.7$\pm$1.0 & 63.5$\pm$0.1 & 64.4$\pm$0.4 & 64.6$\pm$0.5 & \textbf{65.0$\pm$0.5} & \textcolor{gray}{66.4$\pm$0.2} & \underline{64.9$\pm$0.4} & \textcolor{gray}{67.2$\pm$0.5} \\
Homophilous (13) & 66.0$\pm$0.7 & 33.2$\pm$0.4 & 65.6$\pm$0.0 & 66.2$\pm$0.1 & \textbf{67.8$\pm$0.7} & \underline{67.6$\pm$0.6} & \textcolor{gray}{68.1$\pm$0.3} & 66.4$\pm$0.2 & \textcolor{gray}{68.4$\pm$0.3} \\
Heterophilous (10) & \textbf{63.7$\pm$0.5} & 48.1$\pm$2.3 & 60.6$\pm$0.2 & 62.1$\pm$0.9 & 60.5$\pm$0.5 & 61.6$\pm$0.5 & \textcolor{gray}{64.0$\pm$0.3} & \underline{63.1$\pm$1.0} & \textcolor{gray}{65.5$\pm$0.8} \\
\bottomrule
\end{tabular}}
\end{table}
\begin{table}[h]\centering\small
\caption{Effect of the metric that ICDS uses to score the hold-outs, on the four majority-level graphs. ICDS selects the depth by held-out accuracy or by held-out ROC-AUC. All entries are test ROC-AUC, mean over three splits, standard protocol, 20 hold-outs.}
\label{tab:icds_auc}
\setlength{\tabcolsep}{5pt}
\resizebox{\textwidth}{!}{\begin{tabular}{llccccc}
\toprule
 & Depth rule & questions & minesweeper & tolokers & deezer & Mean \\
\midrule
\NPL{} & -- & 0.629 & 0.755 & 0.711 & 0.529 & 0.656 \\
\midrule
\multirow{4}{*}{\LoopA{}} & training depth & 0.440 & 0.798 & 0.689 & 0.510 & 0.609 \\
 & ICDS by accuracy & 0.443 & 0.793 & 0.726 & 0.508 & 0.618 \\
 & ICDS by ROC-AUC & 0.488 & 0.808 & 0.739 & 0.507 & 0.635 \\
 & ICDS by ROC-AUC with branch schedule & 0.657 & 0.835 & 0.740 & 0.505 & 0.684 \\
\midrule
\multirow{4}{*}{\LoopB{}} & training depth & 0.461 & 0.789 & 0.724 & 0.526 & 0.625 \\
 & ICDS by accuracy & 0.466 & 0.786 & 0.723 & 0.505 & 0.620 \\
 & ICDS by ROC-AUC & 0.581 & 0.787 & 0.728 & 0.521 & 0.654 \\
 & ICDS by ROC-AUC with branch schedule & 0.655 & 0.810 & 0.745 & 0.509 & 0.680 \\
\bottomrule
\end{tabular}}
\end{table}

\subsection{Cost of looping and of ICDS}
\label{app:cost}
Looping reduces parameters and storage (12\,MB against 116\,MB) but not training or per-iteration compute. Pretraining time per epoch is unchanged, training memory drops by about a quarter, and one iteration costs as much as one layer of \NPL{}. ICDS runs once per graph and costs $n\,T_{\max}$ block applications for $n$ hold-outs. A single prediction with ICDS is slower than one of \NPL{}, and the speedup applies when the selected depth is reused for later predictions on the graph.

\paragraph{Fewer hold-outs and a smaller maximum depth.} Table~\ref{tab:icds_grid} recomputes ICDS from the stored hold-out curves. Ten hold-outs and $T_{\max}{=}8$ cut the cost to a quarter for \LoopA{} and a third for \LoopB{}, and the mean score changes by $-0.42\%$ to $+0.03\%$ in the four settings, with no significant difference. With five hold-outs it drops by up to $0.6\%$, which is significant in some settings.

\begin{table}[h]\centering\small
\caption{ICDS with fewer hold-outs $n$ and a smaller maximum depth $T_{\max}$. Change in mean score (\%) against the default ICDS ($n{=}20$, $T_{\max}{=}16$ for \LoopA{} and $12$ for \LoopB{}) over the 23 benchmarks and three splits, single pass, both protocols, mean over 200 random draws of $n$ of the stored hold-outs (50 per graph for accuracy, 20 for ROC-AUC). $^{*}$ significant (Wilcoxon, $p{<}0.05$). Cost is $n\,T_{\max}$ relative to the default ICDS, and the break-even point is scaled from the 39 and 62 predictions of the default ICDS on the median graph. The break-even point is the number of predictions that recover the time of ICDS, as a median over the graphs where a prediction is faster than with \NPL{} (21 for \LoopA{} and 18 for \LoopB{}).}
\label{tab:icds_grid}
\setlength{\tabcolsep}{4pt}
\resizebox{\textwidth}{!}{\begin{tabular}{cccccccc}
\toprule
 & & \multicolumn{2}{c}{Standard} & \multicolumn{2}{c}{No smoothing} & & \\
\cmidrule(lr){3-4}\cmidrule(lr){5-6}
$n$ & $T_{\max}$ & \LoopA{} & \LoopB{} & \LoopA{} & \LoopB{} & Cost (1L / 2L) & Break-even predictions (1L / 2L) \\
\midrule
20 & 16 / 12 & 0.00 & 0.00 & 0.00 & 0.00 & 1 / 1 & 39 / 62 \\
10 & 16 / 12 & $-0.07$ & $-0.06$ & $+0.02$ & $+0.01$ & 1/2 / 1/2 & 20 / 31 \\
5 & 16 / 12 & $-0.28^{*}$ & $-0.21$ & $-0.13$ & $-0.17^{*}$ & 1/4 / 1/4 & 10 / 16 \\
20 & 8 & $-0.42^{*}$ & $-0.38$ & $-0.58$ & $-0.03$ & 1/2 / 2/3 & 20 / 41 \\
10 & 8 & $-0.18$ & $-0.32$ & $-0.42$ & $+0.03$ & 1/4 / 1/3 & 10 / 21 \\
5 & 8 & $-0.37^{*}$ & $-0.46^{*}$ & $-0.59$ & $-0.14^{*}$ & 1/8 / 1/6 & 5 / 10 \\
\bottomrule
\end{tabular}}
\end{table}

\paragraph{Size-dependent hold-outs.} Graphs with many labeled nodes need fewer hold-outs, because each hold-out already contains many of them, 4{,}892 on questions. We set $n=\min(20,\max(3,\lceil 10{,}000/m\rceil))$ for $m$ held-out nodes per hold-out, with $T_{\max}{=}8$ when $n<20$. This rule changes ICDS only on the five graphs with the most labeled nodes (Table~\ref{tab:icds_adaptive}). The mean score stays at $64.0\%$ for \LoopA{} and changes from $64.6\%$ to $64.5\%$ for \LoopB{}, with no significant difference, and it barely changes with $2{,}000$ or $5{,}000$ held-out nodes instead of $10{,}000$. On questions, ICDS then takes $6.6$\,s instead of $87.0$\,s for \LoopA{}, and each later prediction takes $1.0$\,s against $4.1$\,s for \NPL{}. We measured these times on questions together in one process and scaled them to the idle-GPU time of the default ICDS (Table~\ref{tab:cost}). ICDS itself could be amortized by predicting the depth from statistics of the labeled context, such as its homophily, which the selected depth follows without pre-smoothing (Fig.~\ref{fig:loop}b).

\begin{table}[h]\centering\small
\caption{ICDS with size-dependent hold-outs, on the five graphs where it differs from the default ICDS. Time of ICDS on one A6000 (split~0). The time of \LoopA{} on questions is measured, and the other times are estimated from the measured time of the default ICDS in proportion to the $n\,T_{\max}$ block applications.}
\label{tab:icds_adaptive}
\begin{tabular}{lcccc}
\toprule
Graph & Context nodes & $n$ & \LoopA{} & \LoopB{} \\
\midrule
questions & 24{,}460 & 3 & 87.0\,s $\to$ 6.6\,s & 130.6\,s $\to$ 13.1\,s \\
amazon-ratings & 12{,}246 & 5 & 21.4\,s $\to$ 2.7\,s & 32.1\,s $\to$ 5.4\,s \\
tolokers & 5{,}879 & 9 & 11.1\,s $\to$ 2.5\,s & 16.7\,s $\to$ 5.0\,s \\
minesweeper & 5{,}000 & 10 & 4.5\,s $\to$ 1.1\,s & 6.6\,s $\to$ 2.2\,s \\
actor & 3{,}648 & 14 & 2.9\,s $\to$ 1.0\,s & 4.2\,s $\to$ 2.0\,s \\
\bottomrule
\end{tabular}
\end{table}

\paragraph{Accuracy and cost.} Table~\ref{tab:tradeoff} combines accuracy and cost for the depth selection of \LoopA{}. The break-even columns give the number of predictions on one graph whose time savings add up to the one-off time of ICDS. On questions, the time of ICDS with size-dependent hold-outs is recovered after three predictions, and on half of the graphs it takes at most 1.1\,s, against 2.7\,s for the default ICDS. For a single prediction on a small graph \NPL{} remains faster. Selecting the branch schedule as well needs hold-out passes for every schedule, which makes ICDS about 5 times longer. With the official ensembles, the time of ICDS is recovered after 1.6 ensembled predictions for \LoopA{} and 2.5 for \LoopB{} on the median graph.

\begin{table}[h]\centering\small
\caption{Accuracy and cost of depth selection for \LoopA{}, single pass, standard protocol. Mean score over the 23 benchmarks as in Table~\ref{tab:main}. Times on one A6000 (split~0). On questions the times were measured together and scaled to the idle-GPU time of the default ICDS (Table~\ref{tab:cost}). Entries marked $\approx$ are estimated, the median times from Table~\ref{tab:icds_adaptive}, multiplied by the ratio measured on questions for the branch schedule, and the mean score with the branch schedule from stored hold-out curves, which for actor and amazon-ratings exist only for 20 hold-outs. Break-even is the number of predictions after which the time saved against \NPL{} exceeds the time of ICDS. Its median is over the 21 graphs where a prediction is faster than with \NPL{}.}
\label{tab:tradeoff}
\resizebox{\textwidth}{!}{\begin{tabular}{lccccc}
\toprule
 & & \multicolumn{2}{c}{questions} & \multicolumn{2}{c}{Median graph} \\
\cmidrule(lr){3-4}\cmidrule(lr){5-6}
Selection & Mean score & ICDS time & Break-even & ICDS time & Break-even \\
 & & & (predictions) & & (predictions) \\
\midrule
Training depth without ICDS & 61.8 & -- & never & -- & never \\
Default ICDS & 64.0 & 87.0\,s & 29 & 2.7\,s & 39 \\
ICDS with size-dependent hold-outs & 64.0 & 6.6\,s & 3 & $\approx$1.1\,s & $\approx$36 \\
\quad with the branch schedule & $\approx$64.8 & 33\,s & 11 & $\approx$5.6\,s & $\approx$180 \\
\NPL{} & 64.6 & -- & -- & -- & -- \\
\bottomrule
\end{tabular}}
\end{table}

\paragraph{Lowering the training cost.} Truncated backpropagation through the loop, as in recurrent-depth language models~\citep{geiping2025huginn}, lowers the cost of pretraining. We keep the first iteration in the computational graph, so that the input encoders still receive gradient, and backpropagate through the last $k$ iterations only. On cora, amazon-photo and coauthor-cs, $k{=}4$ reduces the time of a training step to 0.60 to 0.63 times and its peak GPU memory to 0.44 to 0.54 times that of full backpropagation, and $k{=}8$ reduces them to 0.84 to 1.02 times and 0.76 to 0.81 times. In this first attempt, without tuning, truncation lowers the mean score with ICDS from $64.0\%$ to $56.9\%$ for $k{=}8$ and to $44.4\%$ for $k{=}4$. Truncated training needs further work, for example a schedule that increases $k$ during pretraining, which we leave to future work.

\subsection{Few labeled nodes}
\label{app:lowlabel}
We reduce the labeled context of the benchmarks to 10 or 5 nodes per class and keep the removed nodes in the graph as unlabeled rows. Table~\ref{tab:lowlabel} reports the mean score and the selected depth. With 5 labels per class, only 10 to 75 per graph, ICDS is not significantly better than the training depth. It selects 5.0 iterations on average against 5.1 for the oracle. It is shallower than the oracle in 48\% of the graph--split pairs and deeper in 35\%, so fewer labels make the selection noisier without a clear bias toward shallow depths. Such a bias appears on the label-sparse cSBM of Appendix~\ref{app:loop}, which has weak features and 51 labeled nodes, so that each hold-out has only ten held-out nodes. There ICDS selects 7.2 iterations against 11.8 and is shallower in 72\% of the cases.

We tested six rules on the stored hold-outs (Table~\ref{tab:lowlabel_rules}). Choosing the deepest iteration within one standard error of the best recovers most of the cSBM loss but lowers the benchmarks by up to 1.3\%, because on real graphs a shallow depth is often the best one. No other rule improves the benchmarks significantly, so we keep ICDS.

\begin{table}[h]\centering\small
\caption{Few labeled nodes, \LoopA{}, single pass, standard protocol. Mean score (\%) over the 23 benchmarks and three splits, and accuracy (\%) over the 120 graphs of the label-sparse cSBM. Mean selected depth of ICDS and of the oracle, and share of graph--split pairs where ICDS is shallower or deeper than the oracle.}
\label{tab:lowlabel}
\setlength{\tabcolsep}{4pt}
\resizebox{\textwidth}{!}{\begin{tabular}{lcccccc}
\toprule
Labels & Training depth & ICDS & Deepest within one SE & Depth, ICDS / oracle & Shallower & Deeper \\
\midrule
5 per class & 50.0 & 50.7 & 49.4 & 5.0 / 5.1 & 48\% & 35\% \\
10 per class & 55.0 & 57.2 & 56.0 & 6.2 / 4.8 & 36\% & 43\% \\
Default splits & 61.8 & 64.0 & 63.6 & 6.3 / 6.0 & 32\% & 45\% \\
\midrule
cSBM, 51 labels, weak features & 63.7 & 62.1 & 63.5 & 7.2 / 11.8 & 72\% & 17\% \\
\bottomrule
\end{tabular}}
\end{table}

\begin{table}[h]\centering\small
\caption{Depth-selection rules for few labels, \LoopA{}, single pass, standard protocol. Accuracy (\%) over the 19 informative graphs for the benchmarks and over 120 graphs for each cSBM setting. $^{*}$ significantly different from ICDS (paired Wilcoxon test, $p<0.05$).}
\label{tab:lowlabel_rules}
\setlength{\tabcolsep}{4pt}
\resizebox{\textwidth}{!}{\begin{tabular}{lccccc}
\toprule
Rule & cSBM, label-sparse & cSBM, standard & 5 per class & 10 per class & Default splits \\
\midrule
ICDS & 62.1 & 81.1 & 49.2 & 56.5 & 64.1 \\
\midrule
50 instead of 20 hold-outs & 62.5 & 81.2 & 49.7 & 56.6 & 64.2 \\
Curve smoothed over three iterations & 62.4 & 81.2 & 49.1 & 56.8 & 64.2 \\
Lower confidence bound & 62.1 & 81.1 & 49.2 & 56.7 & 64.1 \\
Within one SE, closest to the training depth & 63.0$^{*}$ & 81.0 & 49.0 & 55.9$^{*}$ & 63.8 \\
Training depth unless the gain exceeds one SE & 62.6$^{*}$ & 81.2 & 49.7 & 56.2$^{*}$ & 64.0 \\
Deepest within one SE & 63.5$^{*}$ & 81.6$^{*}$ & 47.9$^{*}$ & 55.6$^{*}$ & 63.6$^{*}$ \\
\bottomrule
\end{tabular}}
\end{table}

\section{Heterophilous graphs and propagation}
\label{app:heterophily}
This section examines where the looped models lose accuracy on heterophilous graphs and tests ways to limit propagation or to rewire the graph. The mean score and the default ICDS are defined in Appendix~\ref{app:selection}.

\subsection{Where the heterophilous loss comes from}
\label{app:hetero}
Table~\ref{tab:hetero} breaks down the heterophilous loss of Table~\ref{tab:main}. With ICDS the loss comes from questions and from the three WebKB graphs (texas, cornell and wisconsin). On the other six heterophilous graphs, both looped models score slightly higher than \NPL{} on average. The WebKB graphs have only 37 to 51 test nodes, and \NPL{} ranges from 62\% to 87\% over the ten public splits of texas. Over all ten splits and three pretraining seeds, the loss is about 4\% and significant. With the branch schedule selected in context, the mean score over the ten graphs is close to that of \NPL{}, and the loss on the WebKB graphs falls to about 2\%. With the official ensembles and the branch schedule selected for each member, both looped models score significantly higher than \NPL{} on the heterophilous graphs.

\begin{table}[h]\centering\small
\caption{Where the heterophilous loss comes from, single pass, standard protocol. (a) and (c) mean score (\%) over the ten heterophilous graphs and three splits. (b) accuracy (\%) over ten splits and three pretraining seeds. $^{*}$ significantly lower and $^{\dagger}$ significantly higher than \NPL{} (paired Wilcoxon test, $p<0.05$). Oracle rows choose on test labels.}
\label{tab:hetero}
\setlength{\tabcolsep}{5pt}
\begin{tabular}{lccc}
\toprule
 & \NPL{} & \LoopA{} & \LoopB{} \\
\midrule
\multicolumn{4}{l}{\emph{(a) Ten heterophilous graphs}} \\
ICDS & 59.5 & 56.8 & 57.0$^{*}$ \\
\quad questions (ROC-AUC) & 62.9 & 48.8 & 58.1 \\
\quad three WebKB graphs & 74.8 & 67.8$^{*}$ & 67.5$^{*}$ \\
\quad six other graphs & 51.4 & 52.6 & 51.6 \\
ICDS with the branch schedule & 59.5 & 59.7 & 59.3 \\
\quad questions (ROC-AUC) & 62.9 & 65.7 & 65.5 \\
\quad three WebKB graphs & 74.8 & 70.2 & 71.5 \\
\quad six other graphs & 51.4 & 53.4$^{\dagger}$ & 52.2 \\
ICDS for pretraining seeds 0 / 1 / 2 & 59.5 & 56.8 / 57.3 / 56.4 & 57.0$^{*}$ / 58.0 / 57.0 \\
\midrule
\multicolumn{4}{l}{\emph{(b) Three WebKB graphs over ten splits and three pretraining seeds}} \\
Training depth & 73.8 & 68.4$^{*}$ & 68.6$^{*}$ \\
ICDS & 73.8 & 69.8$^{*}$ & 69.9$^{*}$ \\
\quad texas & 75.4 & 71.4$^{*}$ & 71.8$^{*}$ \\
\quad cornell & 67.8 & 64.0$^{*}$ & 63.2$^{*}$ \\
\quad wisconsin & 78.2 & 74.2$^{*}$ & 74.7$^{*}$ \\
ICDS with the branch schedule & 73.8 & 71.4$^{*}$ & 72.1$^{*}$ \\
Oracle depth & 73.8 & 73.2 & 72.6 \\
Oracle depth and branch schedule & 73.8 & 76.2$^{\dagger}$ & 77.0$^{\dagger}$ \\
\midrule
\multicolumn{4}{l}{\emph{(c) Ten heterophilous graphs with the official ensembles}} \\
One depth for all members & 59.5 & 59.5 & 59.2 \\
Depth and branch schedule for each member & 59.5 & 61.4$^{\dagger}$ & 61.5$^{\dagger}$ \\
\bottomrule
\end{tabular}
\end{table}

\subsection{Separating refinement from propagation}
\label{app:variants}
Every looped iteration also propagates. We tested four ways to limit propagation, all built on \LoopA{}. A \emph{learned gate} multiplies the message-passing branch of iteration $t$ by a learned weight in $(0,1)$, initialized at 0.88 and pretrained with the block. An \emph{initial residual} mixes the embedded input back in after every iteration, $H^{(t)}\leftarrow(1-a)H^{(t)}+aH^{(0)}$, as in APPNP~\citep{gasteiger2019appnp} and GCNII~\citep{chen2020gcnii}. We either choose one constant $a\in\{0,0.05,0.1,0.2,0.3,0.5\}$ in context together with $T$ on the trained \LoopA{}, or pretrain a learned weight for each iteration. A \emph{schedule trained into the block} switches message passing off after a random $g\in\{0,1,2,3\}$ in half of the pretraining steps, and $g$ and $T$ are then chosen in context.

In Table~\ref{tab:variants}, only the branch schedule chosen in context reaches the mean score of \NPL{} on the heterophilous graphs. The variants that change the pretraining reach at most 58.8\%. The learned gates stay open, between 0.79 and 0.90 over the iterations, possibly because all graphs share them. A gate conditioned on the labeled context could set the amount of propagation for each graph, which we leave to future work.

\begin{table}[h]\centering\small
\caption{Variants of \LoopA{} that limit propagation. Mean score (\%) over the 23 benchmarks and the ten heterophilous graphs, single pass, standard protocol, three splits.}
\label{tab:variants}
\begin{tabular}{lcc}
\toprule
 & All 23 & Het.\ 10 \\
\midrule
ICDS & 64.0 & 56.8 \\
ICDS with the branch schedule chosen in context & 64.8 & 59.7 \\
Learned gate per iteration & 63.9 & 56.8 \\
Initial residual chosen in context & 64.1 & 56.7 \\
Initial residual learned in pretraining & 64.1 & 58.4 \\
Schedule trained into the block and chosen in context & 64.2 & 58.8 \\
\textcolor{gray}{Oracle schedule chosen with test labels} & \textcolor{gray}{67.4} & \textcolor{gray}{62.1} \\
\NPL{} & 64.6 & 59.5 \\
\bottomrule
\end{tabular}
\end{table}

\subsection{Rewiring in front of NodePFN}
\label{app:rewire}
Table~\ref{tab:rewire} applies recent rewiring and edge-filtering methods to the graph before \NPL{}. We use the official criterion of each published method. Each method has a strength, the share of edges it removes or adds, which we choose for each graph in two ways. In context, the strength is selected on held-out labeled nodes, in the way ICDS selects the depth. On test labels, it is chosen to maximize test accuracy, which shows how much each method could give. DeltaGNN scores edges while a GNN is trained on the target graph, so we keep its information-flow score and drop the trained part. Chosen in context, no method improves \NPL{}. Chosen on test labels, the methods reach $65.2\%$ to $66.6\%$. The methods can help, but the hold-outs do not find the right strength.

\begin{table}[h]\centering\small
\caption{Rewiring in front of \NPL{}. Mean score (\%) over the 23 benchmarks and three splits, single pass, standard protocol, with the strength of each method chosen in context or on test labels. In context, the hold-outs of the four majority-level graphs are scored by ROC-AUC.}
\label{tab:rewire}
\resizebox{\textwidth}{!}{\begin{tabular}{lcc}
\toprule
In front of \NPL{} & Chosen in context & Chosen on test labels \\
\midrule
None & 64.6 & -- \\
Feature-similarity edge filter & 64.0 & 66.0 \\
AFRC edge removal~\citep{fesser2024afrc} & 64.6 & 65.5 \\
Predicted-label edge filter & 64.5 & 65.4 \\
One of the three filters per graph & 64.2 & 66.6 \\
ComFy~\citep{rubiomadrigal2025comfy} & 64.6 & 65.2 \\
FeaSt~\citep{rubiomadrigal2025comfy} & 64.6 & 65.6 \\
Spectral pruning, ProxyDelete max~\citep{jamadandi2024spectral} & 64.6 & 65.6 \\
Spectral pruning, ProxyDelete min~\citep{jamadandi2024spectral} & 63.6 & 65.2 \\
DeltaGNN information-flow score without training~\citep{mancini2026deltagnn} & 64.5 & 66.0 \\
\midrule
\LoopA{} / \LoopB{} with ICDS & 64.0 / 64.6 & -- \\
\bottomrule
\end{tabular}}
\end{table}

\section{Ensembles and training seeds}
\label{app:robustness}
This section evaluates the looped models with the official ensembles and with two more pretraining seeds. The mean score and the default ICDS are defined in Appendix~\ref{app:selection}.

\subsection{Official ensembles}
\label{app:ensemble}
\NP{} is normally used with an ensemble of up to 32 forward passes that differ in feature and class permutations and in preprocessing. Each member is a separate forward pass, so ICDS can select the depth, and the branch schedule, for each member. Table~\ref{tab:ensemble} lists the rules we ran, with accuracy-scored hold-outs on 19 graphs and ROC-AUC-scored hold-outs on the four majority-level graphs. With one depth for all members, the looped models are slightly less accurate than \NPL{}, without a significant difference. With the depth and the branch schedule selected for each member, they are as accurate as \NPL{} on all 23 graphs and more accurate on the heterophilous graphs.

\begin{table}[h]\centering\small
\caption{Official ensembles, standard protocol. Mean score (\%) over the 23 benchmarks and the ten heterophilous graphs, three splits. \NPL{} reaches 67.5 and 59.5. $^{\dagger}$ significantly higher than \NPL{} (paired Wilcoxon test, $p<0.05$).}
\label{tab:ensemble}
\begin{tabular}{lcccc}
\toprule
 & \multicolumn{2}{c}{\LoopA{}} & \multicolumn{2}{c}{\LoopB{}} \\
\cmidrule(lr){2-3}\cmidrule(lr){4-5}
Selection & All 23 & Het.\ 10 & All 23 & Het.\ 10 \\
\midrule
One depth for all members & 66.6 & 59.5 & 67.0 & 59.2 \\
One depth for each member & 66.9 & 59.7 & 67.3 & 59.8 \\
Depth and branch schedule for all members & 67.8 & 61.5$^{\dagger}$ & 67.3 & 60.4 \\
Depth and branch schedule for each member & 67.8 & 61.4$^{\dagger}$ & 68.2 & 61.5$^{\dagger}$ \\
\bottomrule
\end{tabular}
\end{table}

\subsection{Training seeds}
\label{app:seeds}
We pretrained each looped model with two more seeds. Table~\ref{tab:seeds} gives the mean score with ICDS. No model differs significantly from \NPL{} on all 23 graphs. On the heterophilous graphs all six models have a lower mean score, but only \LoopB{} with seed 0 differs significantly.

\begin{table}[h]\centering\small
\caption{Pretraining seeds. Mean score (\%) with ICDS over the 23 benchmarks and the ten heterophilous graphs, single pass, standard protocol, three splits. \NPL{} reaches 64.6 and 59.5.}
\label{tab:seeds}
\begin{tabular}{lcccc}
\toprule
 & \multicolumn{2}{c}{\LoopA{}} & \multicolumn{2}{c}{\LoopB{}} \\
\cmidrule(lr){2-3}\cmidrule(lr){4-5}
Seed & All 23 & Het.\ 10 & All 23 & Het.\ 10 \\
\midrule
0 (Table~\ref{tab:main}) & 64.0 & 56.8 & 64.6 & 57.0 \\
1 & 64.8 & 57.3 & 65.1 & 58.0 \\
2 & 63.8 & 56.4 & 64.6 & 57.0 \\
Mean $\pm$ std over seeds & 64.2 $\pm$ 0.4 & 56.8 & 64.8 $\pm$ 0.2 & 57.3 \\
\bottomrule
\end{tabular}
\end{table}

\section{\texorpdfstring{Related work in detail}{Related work in detail}}
\label{app:related}
\paragraph{Mechanistic studies of depth.} Logit and tuned lenses~\citep{nostalgebraist2020logitlens,belrose2023tunedlens} and studies of layer skipping and stages of inference in language models~\citep{sun2025transformerlayers,lad2025stages} analyze depth layer by layer. We follow the protocol that \citet{balef2026onelayer} built for tabular foundation models and add what the graph setting needs. Switching off one branch of one layer separates refinement from propagation, and the Dirichlet energy and a homophily probe apply only to graphs. Their finding that middle layers are redundant holds here for refinement only. Propagation is needed, and its useful amount is determined by the graph, whereas their loop count is fixed at six. We also find that a tuned evaluation pipeline can hide this dependence (\S\ref{sec:preproc}). We are not aware of a comparable study of a graph foundation model.
\paragraph{Looped and recurrent transformers.} Universal Transformers~\citep{dehghani2019universal} share one block across depth, and looped transformers~\citep{giannou2023looped,saunshi2025latentthoughts} apply a small block repeatedly. For in-context learning, looped transformers have solved data-fitting problems with less than one-tenth of the parameters of a standard transformer~\citep{yang2024looped}, and training linear looped transformers on linear regression provably leads to multi-step preconditioned gradient descent~\citep{gatmiry2024looped}. Recurrent-depth LMs~\citep{geiping2025huginn}, HRM and TRM~\citep{wang2025hrm,jolicoeur2025trm}, elastic-depth LMs~\citep{jeddi2026loopformer} and mixture-of-recursions~\citep{bae2025mor} all train shared blocks that are applied repeatedly. Most of them can vary the number of iterations at test time according to the input difficulty or a compute budget. An adaptive number of iterations also helps looped transformers generalize to longer inputs~\citep{fan2025looped}. Our per-iteration supervision resembles the deep supervision of HRM and TRM. A one-layer model trained without looping collapses when looped at inference (\S\ref{sec:exp}).
\paragraph{What an iteration is.} In recurrent-depth LMs an iteration only refines the representation, and accuracy rises with the number of test-time iterations until it saturates~\citep{geiping2025huginn}. In a PFN for graphs every iteration is also a hop of propagation, the useful number of hops is bounded by the graph (Proposition~\ref{prop:snr}, finite for every $\kappa$ and zero below $\kappa_c$), and accuracy \emph{falls} past the optimum (Fig.~\ref{fig:loop}a). Therefore, test-time depth needs to be selected per graph instead of being scaled up.
\paragraph{Selecting the depth.} Adaptive-depth GNNs~\citep{chien2021gprgnn,spinelli2021adaptive,hevapathige2026adaptivedepth} learn how far to propagate by training on the target graph, and graph diffusion networks~\citep{chamberlain2021grand,choi2023gread} tune the integration time, which plays the role of depth, for each dataset. Models with a halting head~\citep{graves2016act,banino2021pondernet,wang2025hrm} learn an extra output that decides after each iteration whether to continue, and mixture-of-recursions~\citep{bae2025mor} learns a router that sets the number of iterations for each token. Post-hoc stopping rules~\citep{popescu2026adaptiveloop} need no trained halting head, but their thresholds are set on validation data. In a PFN, a halting head would have to be trained on graphs from the prior. ICDS needs no training, because a PFN has labeled context at test time. The per-node rules in Appendix~\ref{app:loop} also set the number of iterations separately for each node, but they are not learned. Latent chain-of-thought for structured-data transformers~\citep{dudley2026latentcot} also iterates at test time, but without propagation over a graph. On random graph models, \citet{wu2023nonasymptotic} and \citet{keriven2022nottoolittle} analyze how much smoothing is optimal, and Appendix~\ref{app:proof} compares Proposition~\ref{prop:snr} with their results.
\paragraph{Rewiring and adaptive propagation.} Rewiring and edge-filtering methods, such as spectral graph pruning~\citep{jamadandi2024spectral}, ComFy~\citep{rubiomadrigal2025comfy}, curvature-based rewiring~\citep{fesser2024afrc} and DeltaGNN~\citep{mancini2026deltagnn}, change the graph on which features are propagated, and adaptive-depth GNNs~\citep{chien2021gprgnn,hevapathige2026adaptivedepth} learn how far to propagate. In both cases a GNN is trained on the target graph. A PFN is never trained on the target graph, so ICDS selects the amount of propagation from the labeled context. Applying the rewiring methods to the graph before \NPL{} does not improve its mean score when their strength is also chosen in context (Appendix~\ref{app:rewire}). A larger receptive field does not guarantee that distant information reaches a node, because messages are compressed at bottlenecks of the graph~\citep{topping2022oversquashing,digiovanni2023oversquashing}. Rewiring, wider hidden states~\citep{choi2024panda} and added nodes that summarize subgraphs~\citep{choi2026fractal} reduce this loss of information, whereas ICDS selects only the number of hops.
\paragraph{Scope.} Our claims concern node classification with PFNs for graphs in the single-pass setting. The mechanistic results are established on \NP{}. On \GP{} we repeat the lens and the branch ablations (Appendix~\ref{app:graphpfn}), and prediction depth also grows with homophily. We do not loop \GP{}, because its backbone is frozen. Looping it would require training the backbone as well, whereas the authors pretrained only the adapters, which already took about 290 A100-hours. We leave this to future work.

\section{\texorpdfstring{Threats to validity and limitations}{Threats to validity and limitations}}
\label{app:threats}
This section expands the closing paragraphs of \S\ref{sec:conclusion}.
\paragraph{Threats to validity.} The depth ICDS selects follows homophily only without pre-smoothing, where the correlation is significant over the 57 informative graph--split pairs ($\rho{=}0.36$ for \LoopA{} and $0.31$ for \LoopB{}, Appendix~\ref{app:loop}). Our conclusions on prediction depth rest on $\ell^\ast$, whose growth with homophily was hypothesized before the experiments, and $\ell_{\text{rep}}$ serves as a descriptive complement. ICDS uses only the labels of the context nodes, and test labels enter only the oracle rules, which Table~\ref{tab:main} shows in gray without ranking. Every setting of $q$ and of the number of hold-outs in Table~\ref{tab:icds_sens} raises the mean accuracy over the training depth, so the gain does not rest on one setting. Proposition~\ref{prop:snr} covers the two-class cSBM. For several classes it is supported by a numerical check and by syn-Cora, on which the selected depth rises with $h$ (Appendix~\ref{app:proof}, Fig.~\ref{fig:loop}d). Every accuracy in \S\ref{sec:mech} and \S\ref{sec:exp} comes from a single pass with one ensemble member, so that each comparison reflects the network alone. This places \NPL{} below the ensembled numbers reported by \citet{choi2026nodepfn}, as detailed in Appendix~\ref{app:mech}.
\paragraph{Limitations.} ICDS runs once per graph and takes a few seconds on most graphs (2.7\,s on the median graph, Table~\ref{tab:cost}), and fewer hold-outs shorten it further, to about a quarter with five (Appendix~\ref{app:loop}, ``One-off cost of ICDS''). The cost of ICDS and that of a prediction grow with the size of the graph. On the largest benchmark, questions with 48,921 nodes, ICDS takes 87\,s once, or 6.6\,s with the number of hold-outs set by the size of the graph (Appendix~\ref{app:cost}), and a prediction then takes 1.0\,s for \LoopA{} against 4.1\,s for \NPL{} (Table~\ref{tab:cost}). With weak features and fewer than about fifty labeled nodes, ICDS falls below the training depth, because the held-out curve overestimates the accuracy of the first iteration (Appendix~\ref{app:loop}, ``When ICDS fails''). ICDS selects one depth per graph, and the label-free per-node rules we evaluated are less accurate than this single depth (Appendix~\ref{app:loop}, ``Per-node depth''). Choosing the branch schedule in context recovers only part of the oracle's gain (Table~\ref{tab:main}, Table~\ref{tab:gate}). On the seven informative heterophilous graphs the looped models remain below \NPL{} in accuracy under every in-context rule (Table~\ref{tab:main_split}), which is consistent with the smoothing that each iteration adds (Appendix~\ref{app:loop}, ``Every iteration smooths''). With the branch schedule chosen by ICDS, \LoopA{} reaches $53.4\%$ on these graphs under the standard protocol, against $52.0\%$ without it and $55.1\%$ for \NPL{}. Over all ten heterophilous graphs, where questions is scored by ROC-AUC, \LoopA{} with the branch schedule scores $59.7\%$ against $59.5\%$ for \NPL{} (Appendix~\ref{app:hetero}), and a loss of about 2\% remains on the three WebKB graphs.

\end{document}